\documentclass[letterpaper,journal]{IEEEtran}
\usepackage[utf8]{inputenc}
\usepackage{amsmath,amsfonts}
\usepackage{algorithmic}
\usepackage{algorithm}
\usepackage{array}
\usepackage[caption=false,font=normalsize,labelfont=sf,textfont=sf]{subfig}
\usepackage{textcomp}
\usepackage{stfloats}
\usepackage{url}
\usepackage{verbatim}
\usepackage{graphicx}
\usepackage{cite}
\usepackage{xcolor}
\usepackage{booktabs}
\usepackage{multirow}
\usepackage{subcaption}
\usepackage{subfig}
\begin{document}

\title{Information Bottleneck Encoded Bidirectional Latent World Model for Predictive Control} 

\author{
        Xuemin Hu,        
        Yinkui Liu,
        Lejun Xia,
        Wei Xie,
        Bo Tang,~\IEEEmembership{Senior Member, IEEE}, \\
        and Long Chen,~\IEEEmembership{Senior Member,~IEEE}
\thanks{This work was supported by the National Natural Science Foundation of China (62273135, 62373356), the Joint Funds of the National Natural Science Foundation of China (U24B20162), the Natural Science Foundation of Hubei Province in China (2025AFA083), the Original Exploration Seed Project of Hubei University (202416403000001). Corresponding author: Long Chen.}

\thanks{Xuemin Hu, Yinkui Liu, Lejun Xia, and Wei Xie are with the School of Artificial Intelligence, Hubei University, Wuhan 430062, China, and Xuemin Hu is also with the Key Laboratory of Intelligent Sensing System and Security (Hubei University), Ministry of Education, Wuhan, Hubei, 430062, China, and the OpenSpace Lab. (e-mail: huxuemin2012@hubu.edu.cn; 2036286930@qq.com; 169146840@qq.com; 2332472402@qq.com)}

\thanks{Bo Tang is with the Department of Electrical and Computer Engineering, Worcester Polytechnic Institute, Worcester, MA, 01609, USA. (e-mail: btang1@wpi.edu)}

\thanks{Long Chen is with the State Key Laboratory of Multimodal Artificial Intelligence Systems and the State Key Laboratory of Management and Control for Complex Systems, Chinese Academy of Sciences, Beijing, 100190, China. Long Chen is also with WAYTOUS Inc., Beijing, 100083, China, the Guangdong Laboratory of Artificial Intelligence and Digital Economy (SZ), Shenzhen 518107, China, the Institute of Artificial Intelligence and Robotics, Xi'an Jiaotong University, Xi'an, 710049, China, and the OpenSpace Lab (e-mail: long.chen@ia.ac.cn).}
}

\markboth{This work has been submitted to the IEEE for possible publication. Copyright maybe transferred without notice.}
{Shell \MakeLowercase{\textit{et al.}}: A Sample Article Using IEEEtran.cls for IEEE Journals}



\maketitle

\begin{abstract}
Model-based reinforcement learning (MBRL) leverages learned environment models to improve sample efficiency and control reliability, among which world models (WMs) have shown strong potential for complex continuous control. However, most existing WM-based methods rely on unidirectional future prediction, which suffers from error accumulation in long-horizon rollouts, and often encode redundant task-irrelevant information, leading to a degraded ability to resist input noise. In this paper, we propose an Information Bottleneck encoded Bidirectional Latent World Model (IBBL-WM), a unified latent world model framework that jointly couples value-guided representation compression and bidirectional latent regularization for predictive control. In this framework, We first design a value-guided information bottleneck learning method named information bottleneck encoder (IBE) for WMs, which retains the decision-relevant information of the input state while minimizing irrelevant information, thus improving noise robustness. To reduce prediction errors and improve control accuracy, we then construct a bidirectional latent world model (BLWM) and jointly optimize forward and backward prediction networks. Extensive experiments on the DMControl and CARLA benchmarks demonstrate that the proposed method consistently outperforms state-of-the-art MBRL approaches in terms of episode reward, success rate, safety-related metrics, etc., indicating more accurate and effective control.
\end{abstract}



\section{Introduction}

\IEEEPARstart{R}{einforcement} learning (RL) is often applied to solve complex control problems and has achieved remarkable results in control fields such as games \cite{guo2025t2vphysbench}, autonomous driving \cite{hu2026Long, Chen2024Mixed}, and robotics \cite{hafner2025mastering, Hu2026Enhancing}. Traditional model-free reinforcement learning (MFRL) can handle control tasks in complex environments by directly learning policies from interactive data \cite{wang2025reinforcement},\cite{mnih2015human}. but they often suffer from low sample efficiency and high safety risk, limiting their applications in fields with high safety requirements, such as autonomous driving \cite{hu2023learning}. Model-based reinforcement learning (MBRL) methods enable agents to perform expected actions in advance by learning internal models of the environment and predicting future states, thus effectively combining prediction and control to achieve more reliable policies \cite{liu2025domain,luo2024survey}. The world model (WM) can predict future states, infer hidden information, and plan adaptive behaviors based on limited observations, and it can also compress high-dimensional observations into low-dimensional and predictable latent representations by joint learning of encoders and dynamical models, as well as simulate the evolution of environmental states in the latent space, thus supporting efficient decisions in the latent space \cite{ha2018worldmodels, hafner2019dream, robine2023smaller}. The combination of WM and MBRL not only improves the efficiency of long-term prediction, but also provides the possibility of generating reliable decisions in complex control tasks, thus becoming a key technical paradigm that promotes the development of MBRL.

\begin{figure}[tb!]
  \centering
  \includegraphics[width=0.5\textwidth]{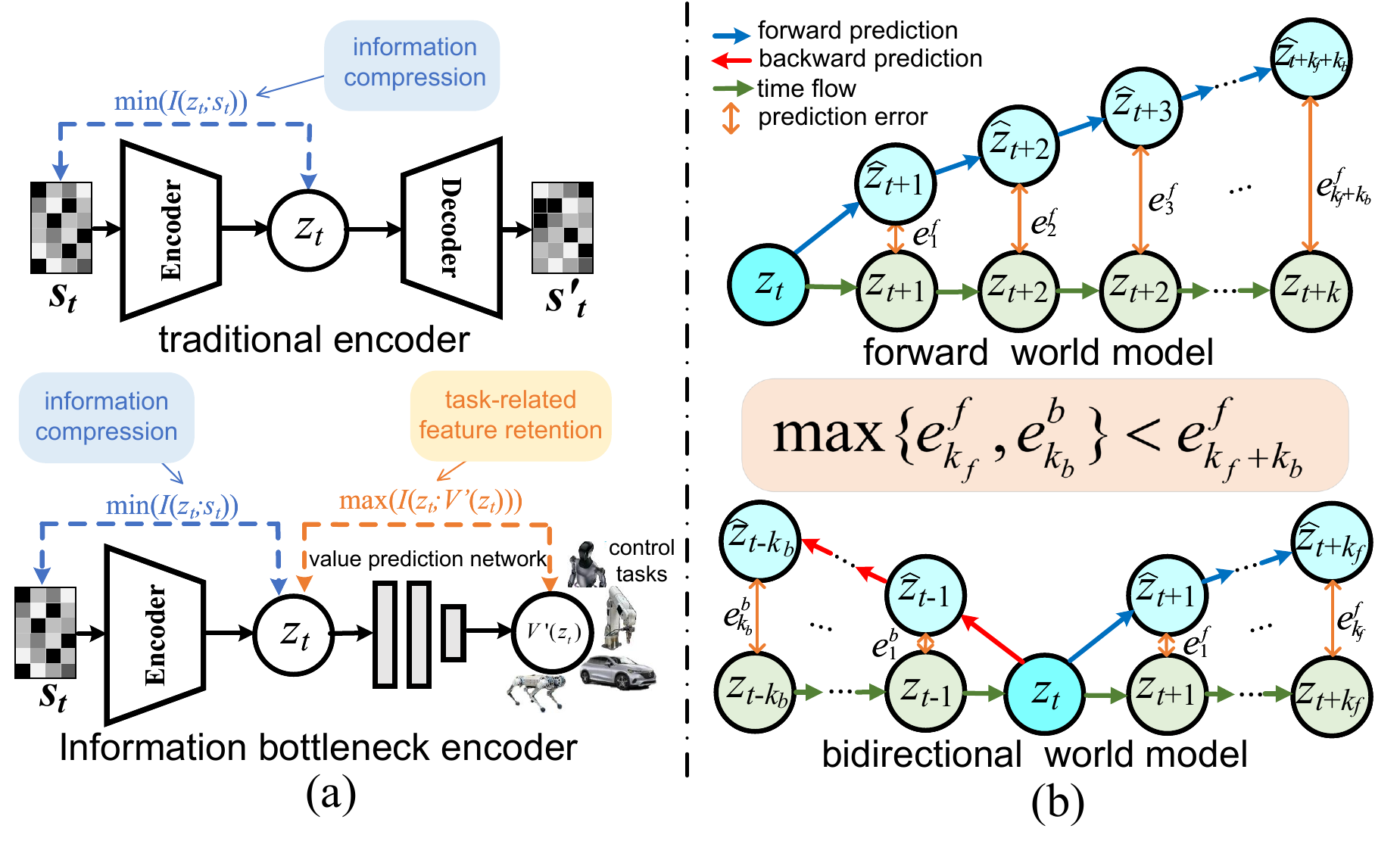}
  \caption{Differences between IBBL-WM and existing WMs. (a) Traditional and information bottleneck encoders. (b) Model errors in forward and bidirectional WMs.  $z_t$ denotes the latent state in WMs at the current time step, and $\hat{z}_{t+1}$ denotes the predicted latent state by WMs at time step $t+1$. 
}
  \label{fig:FP}
\end{figure}

Although WMs show good prospects in MBRL-based control methods \cite{hu2023gaia}, most existing world models perform purely unidirectional future prediction while ignoring past prediction \cite{hansen2022temporal, hafner2019dream}, as shown in Fig. \ref{fig:FP}(b), which can lead to progressive error accumulation in long-horizon rollouts, especially in environments with complex or stochastic dynamics. In this case, the control errors will also increase with the accumulated prediction errors since the learned state model is difficult to accurately model the real dynamic environment. Moreover, commonly adopted encoding strategies in existing WMs, whether reconstruction-oriented \cite{hafner2019dream} or task-oriented \cite{kaiser2019model}, often lack explicit mechanisms to suppress task-irrelevant information, as shown in Fig. \ref{fig:FP}(a), which may adversely affect the ability to resist input noise. 

To mitigate long-horizon prediction errors, some WM methods mainly improve the accuracy and stability of latent dynamics through latent-space modeling or temporal consistency constraints \cite{hansen2022temporal, hafner2019dream}. These methods have substantially improved model-based planning and control, but prediction errors can still accumulate as the rollout horizon increases.
To reduce task-irrelevant information, representation-learning methods in WMs seek to compress latent representations while preserving features relevant to the downstream task \cite{schrittwieser2020mastering}. However, they primarily focus on either improving temporal prediction or controlling the information content of the representation. In particular, excessive compression may remove information that is useful for dynamics prediction, whereas accurate dynamics modeling alone does not guarantee that the learned representation is task-relevant. These methods neither fully address the interaction between long-horizon latent dynamics and task-relevant representation learning nor provide theoretical analysis to address these issues. 

To address these challenges, we propose an \textbf{I}nformation \textbf{B}ottleneck encoded \textbf{B}idirectional \textbf{L}atent \textbf{W}orld \textbf{M}odel (IBBL-WM), a unified latent world model framework that jointly couples value-guided representation compression and bidirectional latent regularization for predictive control. IBBL-WM differs from existing methods by jointly learning a compact, value-relevant latent representation and bidirectionally regularized latent dynamics within the same latent space. This coupling allows the information bottleneck to determine the representation on which the forward and backward transitions are learned, rather than treating representation compression and temporal modeling as independent components, as shown in Fig. \ref{fig:FP}(a) and (b). In conclusion, we offer the following three contributions.

\begin{itemize}
\item{We propose IBBL-WM, a unified latent-space learning framework that jointly couples task-oriented information compression with bidirectional latent dynamics regularization. Unlike simply combining two independent modules, IBBL-WM learns both representation selectivity and temporal dynamics within the same compact, value-relevant latent space, addressing information redundancy and error accumulation in a coordinated manner.} 
\item{We theoretically reveal the intrinsic relations between representation learning by IBE and improving noise robustness}, as well as bidirectional prediction regularization and reducing error accumulation.
\item{A BLWM-based RL method is developed to achieve accuracy and effective policies for complex control tasks.}
\end{itemize}

\section{RELATED WORK}
\subsection{Model-Based Reinforcement Learning}
MBRL methods have evolved into three primary paradigms: data augmentation-based method, model gradient-based method, and planning-based methods. Data augmentation-based methods leverage the model to generate simulated data to augment available data, thus efficiently training a model-free RL policy \cite{feinberg2018model, buckman2018sample}. MBPO\cite{janner2019trust} and MOPO\cite{yu2020mopo} enhance policy learning by using model-generated data. In model gradient-based methods, the learned dynamics model is differentiable, which allows the performance objective of the policy to be directly backpropagated through the model to update the policy parameters \cite{amigo2025first, kaiser2019model, hafner2019dream}, thus significantly improving the sample efficiency and policy stability of MBRL. Planning-based methods use the learned model as an internal simulator to explore the possible futures caused by different action sequences through ``imaging" before interacting with the real environment \cite{chua2018deep, hansen2022temporal}, thus making effective and safe decisions. PETS\cite{chua2018deep} and TD-MPC\cite{hansen2022temporal} perform planning on learned dynamics models using model predictive control (MPC). AlphaGo\cite{silver2016mastering}, MuZero\cite{schrittwieser2020mastering} and EffectiveZero V2\cite{ye2021mastering} employ Monte Carlo tree search (MCTS) to enhance long-horizon planning by jointly learning state representations, rewards, and policies on the learned models. These methods demonstrate significant advantages in improving sample efficiency and robustness for RL methods\cite{he2026incremental},\cite{liu2022reinforcement}, but often suffer from error accumulation during long-horizon prediction and sensitivity to task-irrelevant information\cite{pu2023deep}. Compared to these methods, our method not only reduces the accumulative error, but also improves the ability to resist input noise by learning task-relevant latent representations by the bidirectional WM and information bottleneck encoder.

\subsection{World Models}
Research on world models can be broadly categorized into two major categories, including scene generation and decision-making. Scene generation-based WMs focus on synthesizing environmental observations by learning environmental dynamics to generate virtual data for the interaction with the environment, which can improve the efficiency of sample utilization and data augmentation, as well as the cross-domain transfer ability of control policies. Drive-WM\cite{wang2024driving}, DiffDreamer\cite{cai2023diffdreamer}, NUWA-XL\cite{yin2023nuwa}, AIA-1\cite{hu2023gaia} and UniWorld\cite{lin2025uniworld} are classics. These methods can provide realistic environmental observations and various perceptual information for agents, but the computing overhead is high owing to the processing of high-dimensional data. Decision-making-based WMs, which are widely used in MBRL, synthesize trajectories by recursively predicting future states using dynamic models for efficient planning and control. This kind of method emphasizes matching with task objectives, the ability to distinguish states at different time steps, and efficient planning of decisions-making, without pursuing realistic observations, thus effectively reducing computing overhead. The VMC architecture \cite{ha2018worldmodels} introduced the well-known world-model framework for latent imagination in RL. Dreamer Series \cite{hafner2019dream, hafner2025mastering}, SRORM\cite{zhang2023storm}, and TD-MPC2\cite{hansen2023td} were then developed and achieves significant improvements in specified tasks. Other methods such as AlphaZero\cite{silver2017mastering}, MuZero\cite{schrittwieser2020mastering}, EfficientZero\cite{ye2021mastering}, and EfficientZero v2\cite{wang2024efficientzero} combine with Monte Carlo Tree Search (MCTS) to enable policy optimization without explicit observation modeling. 

Existing WM-based methods adopted several strategies to alleviate the error accumulation associated with long-horizon prediction. One line of work reduces the effective prediction horizon by using short model rollouts. For example, MVE \cite{feinberg2018model}, STEVE\cite{buckman2018sample}, and MBPO\cite{janner2019trust} use short-horizon model-generated trajectories to reduce the influence of compounding model errors. Another line of work learns compact latent dynamics to improve prediction efficiency and stability. Dreamer\cite{hafner2019dream} and TD-MPC\cite{hansen2022temporal} perform imagination or predictive control directly in the latent space, avoiding the need to reconstruct high-dimensional observations during long-horizon prediction. Uncertainty-aware methods such as PETS\cite{chua2018deep} explicitly model predictive uncertainty and use it during model-based planning, which helps account for model uncertainty when evaluating candidate trajectories. In contrast, planning-based value-equivalent methods such as MuZero\cite{schrittwieser2020mastering} and EfficientZero\cite{ye2021mastering} mitigate long-horizon decision errors through tree-based search over learned latent dynamics. These methods achieve good results in addressing long-horizon errors. However, most latent world models still rely primarily on unidirectional forward prediction. Consequently, when a long prediction horizon is required, local prediction errors can progressively propagate through the forward rollout. 

Unlike existing WM-based methods, BLWM integrates the latent world model into the learning process and is specifically designed to bidirectional regularize latent rollout generation for predictive control. BLWM addresses this issue at the latent dynamics learning level by jointly learning forward and backward latent transitions. A long temporal interval is thus decomposed into two shorter prediction processes, reducing the maximum depth over which prediction errors accumulate. This design is complementary to predictive planning methods, where the planner still performs forward imagination using the learned forward model, while the backward model is used during training to provide an auxiliary constraint.


\subsection{Encoding Methods of Environmental States}
The encoder of environmental states in WMs determines the ability to compress and preserve information in the latent space, which significantly affects learning efficiency and control performance. Existing encoding methods can be broadly classified into reconstruction-oriented and task-oriented approaches. Dreamer\cite{hafner2019dream}, as a reconstruction-oriented encoding method, optimizes latent representations by reconstructing observations to preserve environmental details. STORM \cite{zhang2023storm} adopts a categorical VAE-based image encoder and introduces stochastic latent sampling to improve representation robustness. However, reconstruction-oriented objectives tend to preserve a broad range of visual and environmental information, including details that may have limited relevance to the downstream control task. Task-oriented encoding methods instead incorporate decision-related objectives into latent representation learning. For example, TD-MPC\cite{hansen2022temporal} learns latent representations jointly with dynamics and value prediction, while MuZero\cite{schrittwieser2020mastering} learns task-relevant latent states through reward and value prediction without explicitly reconstructing the original observations. Such methods can encourage the latent representation to retain information useful for decision making and therefore avoid the excessive preservation of observation details associated with reconstruction-based objectives.

Nevertheless, task-oriented or value-aware objectives primarily specify which information should be useful for the downstream task, rather than explicitly constraining how much information from the input should be retained. In particular, a value-prediction objective encourages the latent representation to preserve features that are predictive of the value function, but it does not by itself minimize the mutual information between the input state and latent representation. Consequently, information that is not directly penalized by the task objective may still be retained in the latent representation, potentially introducing redundant or task-irrelevant information and reducing the robustness of latent dynamics modeling.

Unlike existing task-oriented or value-aware encoding, IBE explicitly constrains the information content of the latent representation rather than relying solely on downstream task performance to determine which information is retained. This explicit compression–retention trade-off encourages a more compact and task-oriented latent representation and is expected to improve the ability to resist task-irrelevant information.

\section{PRELIMINARIES}
\subsection{World Model-Based Reinforcement Learning}
In this paper, the world model is defined as a framework that learns a latent representation of encoded inputs and a dynamics model to predict future states and potential rewards, thereby enabling the generation of continuous control actions. The dynamic environment in reinforcement learning is typically formalized as a Markov Decision Process (MDP), defined by a tuple $(\mathcal{S}, \mathcal{A}, \mathcal{M^{*}}, \mathcal{R}, \gamma, p_{0})$, where $\mathcal{S} \subseteq \mathbb{R}^{n}$ denotes the continuous state space, with $s \in \mathcal{S}$ representing the current state. $\mathcal{A} \subseteq \mathbb{R}^{m}$ denotes the continuous action space, with $a \in \mathcal{A}$ representing the action at a given time step. The transition dynamics is denoted as $\mathcal{M^{*}}(s'|s,a)$, where $s' \in \mathcal{S}$ is the next state. The reward function is defined as $\mathcal{R}(s,a)$, which gives the reward $r \in \mathbb{R}$ obtained after executing the action $a$ in the state $s$. The discount factor $\gamma \in (0,1]$ balances the immediate and long-term rewards, and $p_{0}$ denotes the distribution over the initial state.

The objective of RL is to learn a parameterized policy $\Pi_{\phi}: \mathcal{S} \mapsto \mathcal{A}$, where $\phi$ denote the learnable parameters so that the expected discounted return is maximized, as shown by Eq. \ref{eq:return}.
\begin{equation}
\mathbb{E}_{\tau \sim \Pi_{\phi}} \Bigg[ \sum_{t=0}^{\infty} \gamma^{t} r_{t} \Bigg], 
\quad r_{t} \sim \mathcal{R}(s_{t}, a_{t}),
\label{eq:return}
\end{equation}
where $\tau = (s_{0}, a_{0}, s_{1}, a_{1}, \ldots)$ is a trajectory generated by iteratively sampling actions $a_{t} \sim \Pi_{\phi}(\cdot | s_{t})$ from the policy and transitioning to the next state $s_{t+1} \sim \mathcal{M^{*}}(s_{t+1}| s_{t}, a_{t})$ according to the true environment dynamics $\mathcal{M^{*}}$.

The primary training objective of the world model is to align the prediction distribution with that of the real environment, which is typically achieved by minimizing the mean squared error (MSE) between the predicted and real next states and rewards, as shown by Eq. \ref{eq:loss}.
\begin{equation}
\begin{aligned}
\min_{\theta}\mathbb{E}_{(s, a, r, s') \sim \mathcal{D}} \Big[
& c_{1} \, \| s' - f_{\theta}(s,a) \|_{2}^{2} + c_{2} \, \| r - R_{\theta}(s, a) \|_{2}^{2}
\Big],
\end{aligned}
\label{eq:loss}
\end{equation}
where $(s,a,r,s') \sim \mathcal{D}$ represents a transition sampled from the replay buffer $\mathcal{D}$. Here, $f_{\theta}(s,a)$ is the learned dynamics model that predicts the next state, and $R_{\theta}(s,a)$ is the learned reward model that predicts the immediate reward. The coefficients $c_{1} > 0$ and $c_{2} > 0$ control the trade-off between the state prediction error and the reward prediction error.


\subsection{Information Bottleneck}
The information bottleneck (IB) theory provides a framework for learning compact representations of data by optimizing the trade-off between retaining relevant information and discarding irrelevant details. Formally, the IB theory aims to find a latent representation $Z$ of the input state $S$ that retains the relevant information by minimizing the mutual information between $S$ and $Z$ to predict the output $Y$ while compressing $S$. The objective is achieved by minimizing Eq. \ref{eq:ib}.
\begin{equation}
\mathcal{L}_{\mathrm{IB}} = I(S; Z) - \beta I(Z; Y),
\label{eq:ib}
\end{equation}
where $I(S;Z)$ is the mutual information between $S$ and $Z$, and $I(Z;Y)$ is the mutual information between $Z$ and $Y$. $\beta$ is used to balance compressing the input $S$ and retaining the information relevant to $Y$. Optimizing the objective within the information bottleneck framework ensures that the learned latent representation $Z$ represents informative task-relevant features in $S$ while minimizing redundant task-irrelevant information, improving the noise robustness of the WM.

\section{Methodology}
The proposed IBBL-WM, which takes the TD-MPC (Temporal Difference Learning for Model Predictive Control)\cite{hansen2022temporal} framework as the baseline, aims to address two main issues, including information redundancy and model errors in existing WM-based RL methods. The information bottleneck theory is first introduced during the encoding process. As illustrated in Fig. \ref{fig:2}, The encoder receives the input state ${s_t}$ and minimizes the mutual information between the input ${s_t}$ and the output ${z_t}$ that is also the latent feature, while the mutual information between ${z_t}$ and the target state value $V'(z_t)$ is maximized through a variational value-prediction objective.
Subsequently, the output latent feature ${z_t}$ from IBE is fed into BLWM, which contains the forward and backward models, as shown in Fig. \ref{fig:3}. By iteratively predicting forward and backward state-reward trajectories ${(\dots\hat{z}_{t-1},\hat{r}_{t-1},z_t,r_t,\hat{z}_{t+1},\hat{r}_{t+1},\dots)}$, BLWM can effectively reduce the model error compared to traditional forward prediction-based WMs. The generated forward and backward state-reward trajectories are stored in the model buffer and subsequently used to train the forward policy network, enabling more precise control decisions.

\subsection{Information Bottleneck Encoder}
Existing encoding methods, which typically compress a high-dimensional input $s_t$ into a deterministic latent feature $z_t$ through an encoder $q_\phi$, almost completely preserve the information contained in the input $s_t$, thus making conditional entropy $H(z_t | s_t)$ is close to 0 \cite{kirsch2020scalable}. 
Consequently, the mutual information $I(z_t; s_t)=H(z_t)-H(z_t|s_t)$ approaches its maximum $H(z_t)$ since entropy values are non-negative, which is inconsistent with the minimization objective $I(z_t; s_t)$ in Eq. \ref{eq:ib}. This easily results in information redundancy.

\begin{figure}[tb!]
  \centering
  \includegraphics[width=0.45\textwidth]{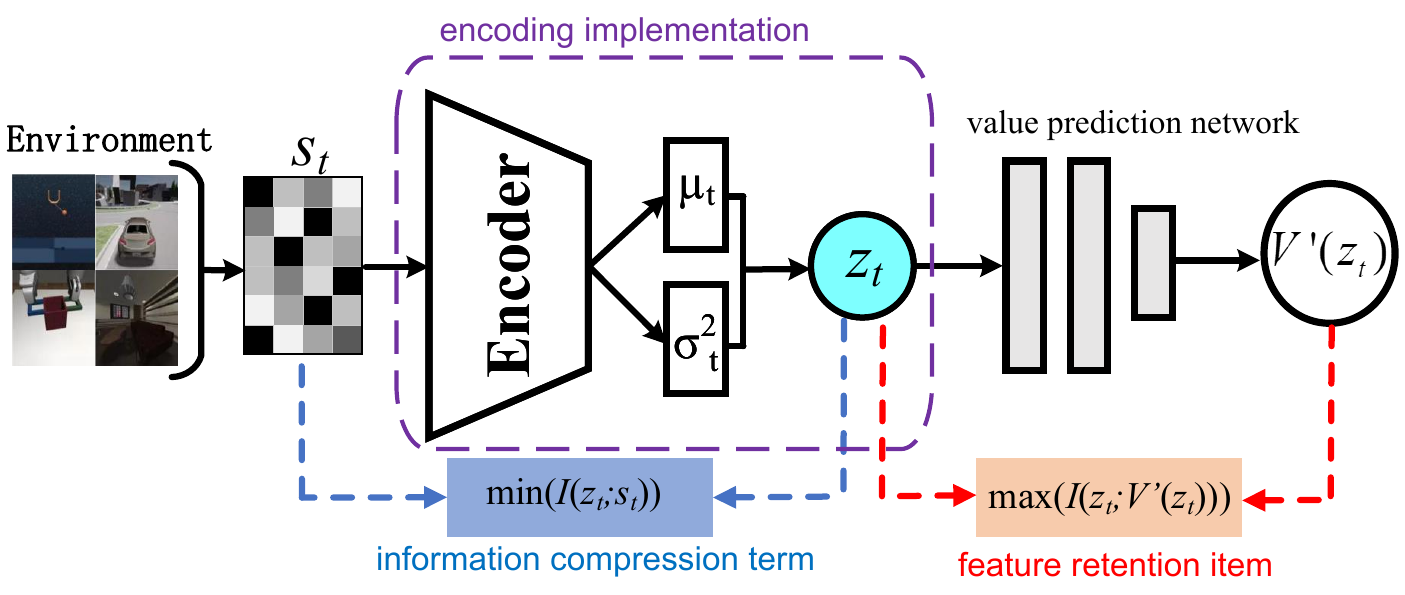}
  \caption{Information bottleneck encoder, where the information compression and feature retention terms are practical surrogates for IB.}
  \label{fig:2}
\end{figure}

Inspired by the information bottleneck theory, we propose a new encoding method, which preserves the value-relevant information of the input state $s_t$ in the latent feature $z_t$, while minimizing irrelevant information, thereby reducing redundancy in $z_t$ and enhancing decision-relevant information. Since the state value function not only facilitates value estimation and policy optimization, but also serves as a fundamental component for deriving optimal policies and achieving predictive control in RL methods \cite{bertsekas2024model}, we define the target variable $Y$ in Eq. \ref{eq:ib} as the state value $V'(z_t)$ of the latent feature to establish a direct link between the encoder output $z_t$ and the control decision.
As shown in Fig. \ref{fig:2}, IBE contains two components: the information compression (IC) term and the feature retention (FR) term.

\textbf{Information Compression Term.} 
In the information bottleneck theory, the encoder is required to allow the latent feature $z_t$ to contain as little redundant information from the input state $s_t$ as possible. A large $I(z_t; s_t)$ indicates that $z_t$ preserves more information of $s_t$, implying a high redundancy. In contrast, a small $I(z_t; s_t)$ indicates that $z_t$ reserves a compact set of highly abstract and task-relevant information. Therefore, by minimizing $I(z_t; s_t)$ to reduce redundant information in the latent representation, the expressiveness of the encoder can be effectively enhanced while improving its noise robustness.

According to the definition of mutual information, $I(z_t; s_t)$ can be expressed as the KL divergence, as shown by Eq. \ref{eq:6}.

\begin{equation}
\begin{aligned}
I(z_t; s_t)=\mathbb{E}_{p(s_t)}\big[D_{KL}(p(z_t|s_t) \Vert p(z_t))\big],
\end{aligned}
\label{eq:6}
\end{equation}
where $p(z_t|s_t)$ denotes the true posterior distribution and $p(z_t)$ is the true marginal distribution. Since $p(s_t)$ is often high-dimensional and analytically intractable, $p(z_t|s_t)$ cannot be directly computed. Within the variational approximation framework \cite{alemi2016deep}, minimizing $I(z_t; s_t)$ can be achieved by minimizing the Kullback–Leibler (KL) divergence between the encoder distribution $q_\phi(z_t|s_t)$ in the latent space and a preset prior distribution $p(z_t)$. In this case, $p(z_t)$ is introduced as the target distribution, and the KL divergence between $q_\phi(z_t|s_t)$ and $p(z_t)$ is used as an upper bound of $I(z_t; s_t)$. We first use the encoder distribution $q_\phi(z_t|s_t)$ to approximate $p(z_t|s_t)$. Then, we introduce $p(z_t|s_t)$ into the numerator and denominator of the logarithmic term, and expand it according to the logarithmic property, as shown by Eq. \ref{eq:8}.




\begin{equation}
\begin{aligned}
&\mathbb{E}_{p(s_t)}[D_{KL}(p(z_t|s_t)\Vert p(z_t))]  \\
&\approx \mathbb{E}_{p(s_t)} \big[ D_{\mathrm{KL}}( q_\phi(z_t \mid s_t) \,\|\, p(z_t) ) \big]\\
&=  \mathbb{E}_{p(s_t)}\!\Bigg[
    \int q_{\phi}(z_t|s_t)
    \log \frac{q_{\phi}(z_t|s_t)}{p(z_t|s_t)}\,dz_t
\Bigg] \\[4pt] &\quad 
+ \mathbb{E}_{p(s_t)}\!\Bigg[
    \int q_{\phi}(z_t|s_t)
    \log \frac{p(z_t|s_t)}{p(z_t)}\,dz_t
\Bigg].
\end{aligned}
\label{eq:8}
\end{equation}
where the first term is the variational approximation error which is the KL divergence between $q_{\phi}(z_t|s_t)$ and $p(z_t|s_t)$, and the second term is the approximate mutual information $I(z_t;s_t)$ according to the definition of mutual information. Therefore, Eq. \ref{eq:8} can be also expressed by Eq. \ref{eq:9}.

\begin{equation}
\begin{aligned}
\mathbb{E}_{p(s_t)}[D_{\mathrm{KL}}(p(z_t|s_t)\|p(z_t))]  \\
\approx\; \mathbb{E}_{p(s_t)}\!\left[
    D_{\mathrm{KL}}(q_{\phi}(z_t|s_t)\|
\right. 
&\left.  p(z_t|s_t))
\right] +\; I(z_t; s_t).
\end{aligned}
\label{eq:9}
\end{equation}

According to the property of KL divergence $\mathbb{E}_{p(s_t)}\!\left[D_{\mathrm{KL}}(q_{\phi}(z_t|s_t)\,\|\,p(z_t|s_t))\right] \ge 0$,
the upper bound for $I(z_t;s_t)$ can be obtained, as shown by Eq. \ref{eq:IB_upperbound}.
\begin{equation}
I(z_t; s_t) \le 
\mathbb{E}_{p(s_t)}\!\left[
D_{\mathrm{KL}}(q_{\phi}(z_t|s_t)\,\|\,p(z_t))
\right].
\label{eq:IB_upperbound}
\end{equation}

Following Variational Autoencoder (VAE) \cite{kingma2013auto}, the encoder distribution $q_{\phi}(z_t|s_t)$ is modeled as a Gaussian distribution, where the mean and variance are obtained from the encoder network. The preset prior distribution $p(z_t)$ is defined as a multivariate standard Gaussian, which constrains $z_t$ to be compressed along the direction of information minimization.

\textbf{Feature Retention Term.} 
To prevent excessive compression from discarding task-relevant information, we add a value prediction head after the encoder and instantiate the target variable $Y$ in the IB objective as the target state value $V'(z_t)$. By maximizing $I(z_t;V'(z_t))$, the latent representation $z_t$ is encouraged to retain information predictive of long-term returns. Since the true conditional density $p(V'(z_t)|z_t)$ is intractable, we introduce a variational distribution $q_{\phi}(V'(z_t)|z_t)$. By the Barber–Agakov lower bound \cite{barber2003information}, the mutual information satisfies Eq. \ref{eq111}.

\begin{equation}
\begin{aligned}
I(z_t;V'(z_t))
&= H(V'(z_t))+
\mathbb{E}_{p(z_t,V'(z_t))}
  [\log p(V'(z_t)|z_t)]\\
&\geq H(V'(z_t))+
\mathbb{E}_{p(z_t,V'(z_t))}
  [\log q_{\phi}(V'(z_t)|z_t)].
  \end{aligned}
  \label{eq111}
  \end{equation}

The target value is computed by a separate target network and treated as a fixed supervisory signal via stop-gradient at each optimization step. Thus, $H(V'(z_t))$ is constant with respect to the current parameters, and maximizing the lower bound is equivalent to maximizing $\mathbb{E}[\log q_{\phi}(V'(z_t)|z_t)]$.

\begin{equation}
q_{\phi}(V'(z_t)|z_t)=
\mathcal{N}
\left(
V'(z_t);
V'_{\phi}(z_t),
\sigma_V^2
\right),
\label{eq122}
\end{equation}
where $V'_{\phi}(z_t)$ denotes the predicted value and $\sigma_V^2$ is fixed. The corresponding negative log-likelihood is shown by Eq. \ref{eq12a}

\begin{equation}
-\log q_{\phi}(V'(z_t)|z_t)=\\
\frac{1}{2\sigma_V^2}
\left|
V'_{\phi}(z_t)-V'(z_t)
\right|^2
+
\frac{1}{2}\log(2\pi\sigma_V^2).
\label{eq12a}
\end{equation}

Therefore, minimizing the prediction loss represented by MSE is equivalent to maximizing the Barber--Agakov variational lower bound of $I(z_t;V'(z_t))$ in the case of adding a positive scaling factor and an additive constant. The target value $V'(z_t)$ is calculated following TD-MPC \cite{hansen2022temporal}.

In conclusion, the optimization objective of the IBE $L_{IBE}$ consists of two terms mentioned above, IC and FR. For simplicity, we assume a fixed variance Gaussian likelihood. Since the variance term only introduces a constant scaling factor for the MSE objective, it is absorbed into the weighting coefficient $\beta_{IBE}$, as shown by Eq. \ref{eq13}.

\begin{equation}
\begin{aligned}
    L_{IBE} &= \mathbb{E}_{p(s_t)} \big[ D_{\mathrm{KL}}\big(q_{\phi}(z_t|s_t)\,\|\,p(z_t)\big) \big] \\
    &\quad + \beta_{IBE} \big\|V_{\phi}'(z_t) - V'(z_t)\big\|^2.
\end{aligned}
\label{eq13}
\end{equation}

Eq. \ref{eq13} is a variational surrogate of the information bottleneck objective in Eq. \ref{eq:ib}, where the KL divergence term provides an upper bound on $I(z_t;s_t)$, and the value prediction loss corresponds to maximizing a variational lower bound of $I(z_t;V'(z_t))$ under a Gaussian likelihood assumption.

We note that while the proposed information bottleneck objective draws inspiration from classical information-theoretic principles, it is a variational and task-oriented surrogate rather than a strict mutual information maximization, which prioritizes value-relevant feature retention and computational tractability. Since directly computing mutual information between high-dimensional inputs and latent states is intractable, using the value function as a proxy biases representation learning toward task-relevant information, maintaining the spirit of the IB principle while being practical for model-based RL. Hence, the IB formulation should be interpreted as a practical regularization technique rather than a formal mutual information optimization.


\subsection{Bidirectional Latent World Model}

\begin{figure*}[tb!]
  \centering
  \includegraphics[width=0.95\textwidth]{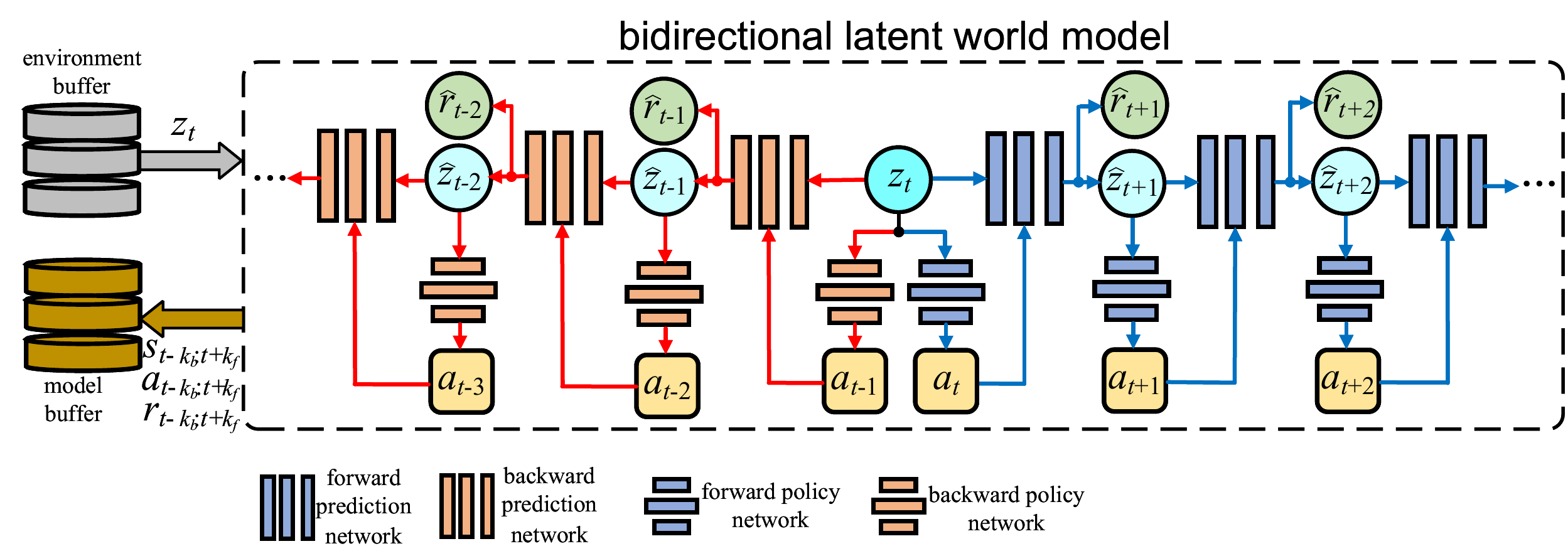}
  \caption{Framework of the bidirectional latent world model. The agent interacts with the environment by executing the current forward policy, and the interaction data are stored in the environment buffer $D_{\text{Env}}$. The initial states are selected according to the Boltzmann distribution to perform bidirectional rollouts. The data generated from these rollouts are then stored in the model buffer $D_{\text{model}}$ for subsequent policy optimization.}
  \label{fig:3}
\end{figure*}

The predictive model is the core of WM-based RL methods, enabling agents to make decisions by learning state transitions and rewards. Existing world models typically focus on forward prediction that is also the future state prediction, leading to high prediction errors. In this case, we propose the bidirectional latent world model to simultaneously predict past and future latent states and rewards, achieving more precise predictive control compared to existing forward prediction WMs. As shown in Fig. \ref{fig:3}, the proposed BLWM consists of forward and backward prediction models, as well as the corresponding policy networks. Specifically, the forward and backward prediction models predict the latent representations and rewards of future and past time steps, respectively, while the forward and backward policy networks generate the corresponding actions conditioned on the predicted latent representations. 



To prove that bidirectional prediction can reduce the model error in WMs, we first provide a Lemma with an assumption.

\textit{\textbf{Lemma 1.}
To measure the distance between two probability distributions $p_1$ and $p_2$, the Total Variation Distance (TVD) \cite{levin2026markov}, which is denoted by $d_{\mathrm{TV}}(p_1 || p_2)$, is used in this paper.
}

\textit{
Assume that the learned model has one-step prediction errors. Specifically, for the forward model $p^f$ and backward model $p^b$: 
\begin{equation}
\max_{z,a} d_{\mathrm{TV}}\big(\hat{p}^f(\cdot|z,a)\,\|\,p^f(\cdot|z,a)\big) \le \varepsilon_m^f,
\end{equation}
\begin{equation}
\max_{z',a} d_{\mathrm{TV}}\big(\hat{p}^b(\cdot|z',a)\,\|\,p^b(\cdot|z',a)\big) \le \varepsilon_m^b,
\end{equation}
where $\hat{p}^f$ and $\hat{p}^b$  denote the transition probability distributions of the forward and backward prediction models of WMs, respectively. $p^{f}$ and $p^{b}$ denote the forward and backward transition distributions of the real environment, respectively. $\epsilon^f_m$ and $\epsilon^b_m$ denote the one-step forward and backward prediction errors, respectively. 
}

\textit{
Similarly, for the policy networks and the behavior policies, their approximation errors satisfy:
\begin{equation}
\max_{z} d_{\mathrm{TV}}\big(\hat{\pi}^f(\cdot|z)\,\|\,\pi^f(\cdot|z)\big)\le \varepsilon_\pi^f,
\end{equation}
\begin{equation}
\max_{z'} d_{\mathrm{TV}}\big(\hat{\pi}^b(\cdot|z')\,\|\,\pi^b(\cdot|z')\big)\le \varepsilon_\pi^b,
\end{equation}
where 
$\pi^f$ and $\pi^b$ denote the forward and backward behavior policies, respectively. $\hat{\pi}^f$ and $\hat{\pi}^b$ denote the forward and backward policy networks, respectively.
}



\textit{
For a rollout starting from the current state $z_t$ using the backward model, the TVD between the predicted state distribution $\hat{p}^b_{t-k}(z)$ and the true state distribution $p^b_{t-k}(z)$ satisfies Eq. \ref{eq::TVD_PSDandTSD}.
}
\begin{equation}
d_{\mathrm{TV}}\big(\hat{p}^b_{t-k}(z) \parallel p^b_{t-k}(z)\big) 
\le k \varepsilon^b,
\label{eq::TVD_PSDandTSD}
\end{equation}
\textit{
where $\varepsilon^b = \varepsilon_m^b + \varepsilon_\pi^b$ represents the one-step total error bound of the backward model. The rollout error analysis is conditioned on the sampled anchor state $z_t$. The encoder-induced error is treated as an initial representation error of the anchor state rather than an accumulated transition error. For consistency in exposition, the encoder-induced error is omitted here. Detailed discussions and derivations are provided in Appendix A.
}


In the training stage, we perform a forward rollout of $k_f$ steps and a backward rollout of $k_b$ steps starting from the current state $z_t$ sampled from the real experience replay buffer, generating an imagined trajectory of total length $k_f + k_b$ by the bidirectional model. Forward and backward rollouts form two independent propagation chains initialized from the current time step $t$, and errors do not accumulate across directions. For any time step $i \in [-k_b, k_f]$, the TVD between the predicted
latent-state distribution $\hat p_i^f(z)$ and the true latent-state
distribution $p_i^f(z)$ satisfies Eq. \ref{Eq::DVT_LatAndReal}.
\begin{equation}
\max_{i \in [-k_b, k_f]} d_{\mathrm{TV}}\big(\hat{p}_i^f(z)\,\|\,p_i^f(z)\big)
\le
\max\big(k_b \cdot \varepsilon^b,\; k_f \cdot \varepsilon^f\big).
\label{Eq::DVT_LatAndReal}
\end{equation}

The proposed bidirectional model is designed to reduce the accumulated prediction error in rollout rather than the one-step prediction error. A traditional unidirectional forward model performs a rollout with the length $L = k_f + k_b$ starting from the current state $z_t$ from the real experience replay buffer. According to Lemma 1, its cumulative error upper bound is $(k_f + k_b)\varepsilon^f$.

\textit{\textbf{Theorem 1.}
The maximum accumulated error of the bidirectional model is $\max\big(k_b \cdot \varepsilon^b,\; k_f \cdot \varepsilon^f\big)$. If the one-step cumulative errors of the forward and backward models satisfy $\varepsilon^b \le C \varepsilon^f$ and $C < 1 + \frac{k_f}{k_b}$, Eq. \ref{eq:Theo1} is valid.
}

\begin{equation}
\max\big(k_b \cdot \varepsilon^b,\; k_f \cdot \varepsilon^f\big)<(k_b + k_f)\varepsilon^f,
\label{eq:Theo1}
\end{equation}
\textit{
where $C$ is a constant. }

The proof for Theorem 1 and its empirical verification are provided in Appendix B and Appendix C, respectively. 

Eq. \ref{eq:Theo1} shows that the bidirectional model decomposes a long prediction horizon of length $k_b+k_f$ into two shorter rollout processes with the lengths $k_b$ and $k_f$, which reduces the depth that the model error accumulates, leading to a tighter error bound. Under the specified error-ratio condition, the bidirectional model yields a strictly tighter upper bound on the maximum rollout error than the forward-only model with the same total rollout length. However, irreversible or stochastic dynamics may lead to multimodal predecessor-state distributions, potentially increasing the complexity of backward distribution modeling and the associated approximation error. While such uncertainty does not invalidate the general error bound, a sufficiently large backward approximation error may violate the sufficient condition required for the tighter bound. Importantly, the proposed backward model learns to approximate the conditional distribution of preceding latent states from replay-buffer trajectories, rather than recovering the exact inverse of the physical dynamics, so it serves as an auxiliary for backward prediction and temporal-consistency learning without requiring strict environmental reversibility.

The proposed bidirectional latent world model consists of forward and backward prediction models that are used to predict future and past states, respectively, and forward and backward policy networks that are used to  predict future and past actions, respectively.

\textbf{Forward and Backward Prediction Models.} Since WM-based RL methods require to predict the state and reward for sampling in the learning process, the forward and backward prediction models in our bidirectional latent WM both consist of two components, including the latent feature prediction network for fitting the dynamics model and the reward prediction network. Given the latent feature $z_t$ and action $a_t$ at time step $t$, the forward latent feature prediction network and reward prediction output the next latent feature $z_{t+1}$ and the immediate reward $r_t$, respectively. Symmetrically, the backward latent feature prediction network and reward prediction outputs the previous latent feature $z_{t-1}$ and the corresponding reward $r_{t-1}$, respectively.

During training, both the forward and backward prediction models are optimized by minimizing the MSE loss between the predicted and ground-truth latent features and rewards, respectively, which are shown by Eq. \ref{eq:19}.
\begin{equation}
\begin{aligned}
\mathcal{L}_f &= \sum_t \left[\alpha_1 \|\hat{z}_{t+1} - z_{t+1}\|^2 + \beta_1 \|\hat{r}_t - r_t\|^2 \right], \\
\mathcal{L}_b &= \sum_t \left[\alpha_2 \|\hat{z}_{t-1} - z_{t-1}\|^2 + \beta_2 \|\hat{r}_{t-1} - r_{t-1}\|^2 \right],
\end{aligned}
\label{eq:19}
\end{equation}
where $\hat{z}_{t+1}$ and $\hat{z}_{t-1}$ denote the next and previous step latent features predicted by the forward and backward latent feature prediction networks, respectively. $\hat{r}_t$ and $\hat{r}_{t-1}$ denote the current step and previous rewards predicted by the forward and backward reward prediction networks, respectively. $z_{t+1}$, $z_{t-1}$, $r_t$, and $r_{t-1}$ denote the corresponding ground truth. $\alpha_1,\alpha_2,\beta_1$ and $ \beta_2$ are weighting factors. Following the settings in TD-MPC \cite{hansen2022temporal}, $\alpha_1=\alpha_2=2$, and $\beta_1=\beta_2=0.5$.


Under a local bounded-error assumption, the accumulated error over a $k_b$-step backward rollout satisfies $e_{k_b}^f \leq k_b\varepsilon^b$. This bound does not require the physical dynamics to be globally invertible. Instead, it characterizes the error accumulation of the backward predictor within the local data distribution.


\textbf{Forward and Backward Policy Networks.} Following the baseline TD-MPC \cite{hansen2022temporal}, both the forward and backward policy networks adopt a three-layer MLP, which takes the latent features encoded by the IBE as the input and outputs the parameters $(\mu,\sigma)$ of action distributions. The final control actions are obtained through reparameterization sampling followed by a $tanh$ operation to constrain them within $[-1,1]$.

The forward policy network $\pi_{\phi_f}^f$ serves as the policy executor and is directly optimized in the latent space. It is also used to initialize action distributions for Cross-Entropy Method (CEM)-based planning. We introduce an optimization objective based on the value function $Q_\phi(z_t, a_t)$ and perform policy gradient updates in the latent space. Specifically, given a trajectory $\Gamma$ sampled from the model buffer $\mathcal{D}_{model}$, the optimization objective is shown by Eq \ref{eq:21}.

\begin{equation}
J_{\pi_{\phi_f}^f}(\phi_f; \Gamma) = -\sum_{i=t}^{t+H} \lambda^{i-t} Q_\phi(z_i, \pi_{\phi_f}^f(sg(z_i))),
\label{eq:21}
\end{equation}
where $\lambda \in (0,1]$ is the time discount factor to balance the contribution of the short-term and long-term values. $\pi_{\phi_f}^f(sg(z_i))$ denotes the action generated by the policy under the latent feature. $sg(\cdot)$ indicates stop-gradient, which prevents the policy optimization from interfering with the WM's learning process. In the optimization process, by minimizing $J_{\pi_{\phi_f}^f}(\phi; \Gamma)$, the forward policy learns an action distribution in the latent space that maximizes the task reward, thus achieving efficient decision and control performance.

Similarly to the forward policy network, we also introduce a backward policy $\pi_{\phi_b}^b(z_t)$ to obtain backward trajectory sampling. Inspired by \cite{eysenbach2022mismatched}, 
we adopt Maximum Likelihood Estimation (MLE) to learn a complete action probability distribution to handle the inherent uncertainty in the backward transition. 
The optimization of the backward policy relies on the data $(z_{t+1},a_t)$ in the environment buffer $D_{env}$. The loss function is shown by Eq. \ref{eq:22}.

\begin{equation}
L_{\pi_{\phi_b}^b} = -\sum_{t=1}^{H} \log \pi_{\phi_b}^b(a_t | z_{t+1}).
\label{eq:22} 
\end{equation}

It is noted that the backward policy is not an executable control policy but an auxiliary latent-space predictor optimized on replay-buffer trajectories. The latent backward model is used during world-model training as an auxiliary temporal-consistency regularizer and is not directly involved in CEM optimization. Specifically, bidirectional prediction training encourages the latent representation to capture temporally consistent information from both forward and backward transitions, improving the performance of the learned latent predictors. During planning, CEM relies on the learned latent forward predictor to predict the outcomes of candidate action sequences and evaluate them according to the task objective. The forward policy provides a task-informed proposal distribution to guide the generation of candidate action sequences. 
In this case, bidirectional prediction training can enable the forward policy to generate more promising candidate sequences and improve planning stability.

\textbf{Execution Flow.} The optimization process is shown by Algorithm \ref{alg:bi_tdmpc}. During the training stage, sampled data from $\mathcal{D}_{env}$ are used to train the forward and backward prediction models of BLWM, which generate simulated trajectories that are stored in $\mathcal{D}_{model}$ to optimize the forward policy $\pi_{\phi_f}^f(z_t)$. Moreover, the backward policy $\pi_{\phi_b}^b$ is optimized using the data from the $\mathcal{D}_{env}$. During online interaction and deployment, IBBL-WM follows a receding-horizon model-based RL scheme. At each control step, the current observation is encoded as a latent feature $z_t$ by IBE and entered into BLWM at each decision step, where only the forward prediction model and the forward policy are used to obtain the optimized control action $a_t$. The resulting transition is added to $\mathcal{D}_{env}$. The optimized action is then executed in the environment, after which a new observation is obtained and the planning process is repeated. Consequently, model prediction errors are continuously corrected by the environmental observations through the closed-loop interaction, rather than accumulating over the entire episode in an open-loop manner.

It is important to emphasize that the backward policy and backward prediction models are used only during training. They are learned from previously collected trajectories stored in the replay buffer and serve as auxiliary regularization mechanisms for latent representation and trajectory learning. During online interaction and deployment, the agent performs planning and action selection exclusively using the forward policy and forward dynamics model. Although the backward branch utilizes future latent states from replay-buffer trajectories during training, this does not introduce information leakage into policy execution, and future observations are used only as supervision signals for offline parameter optimization. The deployed controller never receives future observations or latent states and relies solely on current observations and forward planning. Therefore, the proposed framework remains fully causal during inference.

\begin{algorithm}[h]
\caption{Optimization of IBBL-WM}
\label{alg:bi_tdmpc}
\begin{algorithmic}[1]
\REQUIRE World-model parameters $\theta$; encoder and critic parameters $\phi$; forward policy parameters $\phi_f$; backward policy parameters $\phi_b$; learning rates $\eta,\eta_{\phi_f},\eta_{\phi_b}$; target EMA rate $\tau$; buffers $\mathcal{D}_{\text{env}},\mathcal{D}_{\text{model}}$; horizons $H,n_{\text{step}}$; rollout lengths $k_f,k_b$; minimum policy std $\sigma_{\min}$
\STATE Initialize $\theta,\phi,\phi_f,\phi_b$, set $\phi^-\leftarrow\phi$, and initialize empty buffers $\mathcal{D}_{\text{env}}$ and $\mathcal{D}_{\text{model}}$.
\FOR{environment step $t=1,\dots,T$}
    \STATE \textbf{Environment Interaction:}
    \STATE Observe $s_t$ and encode $z_t\sim q_\phi(z_t\mid s_t)$.
    \STATE $a_{0:H}^*\leftarrow\mathrm{CEM}(z_t;\text{forward prediction model }\theta,\pi_{\phi_f}^f)$ \COMMENT{sample action sequence}
    \STATE Execute $a_t=a_0^*$ and add $(s_t,a_t,r_t,s_{t+1})$ to $\mathcal{D}_{\text{env}}$.
    \STATE \textbf{Model and Critic Learning:}
    \STATE Sample a dynamics window of length $n_{\text{step}}$ and a representation/critic window of length $H$ from $\mathcal{D}_{\text{env}}$.
    \STATE Encode $z_i\sim q_\phi(z_i\mid s_i)$; set $\bar z_i=\mathrm{sg}(z_i)$ and $\bar z_i^-=q_{\phi^-}(z_i\mid s_i)$.
    \STATE Compute $\mathcal{L}_f+\mathcal{L}_b$ by Eq.~\ref{eq:19} with targets $\bar z_{i+1}$ (forward) and $\bar z_i$ (backward).
    \STATE Compute the TD targets $V_{\mathrm{target},i}$ and the critic loss $\mathcal{L}_{\mathrm{TD}}=\sum_i\big(Q_\phi(z_i,a_i)-V_{\mathrm{target},i}\big)^2$.
    \STATE Compute the information bottleneck loss $\mathcal{L}_{\mathrm{IBE}}$ by Eq.~\ref{eq13}.
    \STATE Update the world model, encoder, and critic: $\theta,\phi\leftarrow\theta,\phi-\eta\nabla_{\theta,\phi}(\mathcal{L}_f+\mathcal{L}_b+\mathcal{L}_{\mathrm{TD}}+\mathcal{L}_{\mathrm{IBE}})$.
    \STATE \textbf{Bidirectional Rollout:}
    \STATE Sample $B$ high-value anchor states $\{s_i\}$ from $\mathcal{D}_{\mathrm{env}}$.
    \FOR{each $s_i$}
        \STATE Encode $z_i\sim q_\phi(z_i\mid s_i)$.
        \STATE Roll out forward $k_f$ steps with $\pi_{\phi_f}^f(\cdot\mid z,\sigma_{\min})$ and backward $k_b$ steps with $\pi_{\phi_b}^b(\cdot\mid z,\sigma_{\min})$ through the prediction models.
        \STATE Add the generated latent-action trajectories to $\mathcal{D}_{\text{model}}$.
    \ENDFOR
    \STATE \textbf{Policy Optimization:}
    \STATE Update $\phi_f\leftarrow\phi_f-\eta_{\phi_f}\nabla_{\phi_f}J_{\pi_{\phi_f}^f}(\phi_f;\Gamma)$ with $\Gamma\sim\mathcal{D}_{\text{model}}$ by Eq.~\ref{eq:21}, keeping $Q_\phi$ fixed.
    \STATE Update $\phi_b\leftarrow\phi_b-\eta_{\phi_b}\nabla_{\phi_b}L_{\phi_b}$ with $L_{\phi_b}=-\sum_i\log\pi_{\phi_b}^b(a_i\mid z_{i+1})$ on $\mathcal{D}_{\text{env}}$ by Eq.~\ref{eq:22}.
    \IF{$t\bmod F=0$}
        \STATE $\phi^-\leftarrow\tau\phi+(1-\tau)\phi^-$.
    \ENDIF
\ENDFOR
\end{algorithmic}
\end{algorithm}

\section{EXPERIMENTS}
\subsection{Experimental Settings}
To evaluate the performance of IBBL-WM, comprehensive experiments were conducted in DeepMind Control Suite (DMControl) and CARLA. DMControl is a simulator to train and testing various robotic control tasks including quadruped, hopper, and walker, where we select 16 typical continuous control tasks, covering from simple single-joint control to multi-joint systems with complex dynamic constraints, and the experimental setups follow \cite{hansen2022temporal}\cite{hafner2025mastering}. 
The observation is from the original state of DMControl, and the actions are continuous control signals. CARLA is a simulator for developing autonomous driving systems, which provides realistic road scenarios, dynamic traffic participants, and physically accurate vehicle dynamics models, enabling effective evaluation in complex environments for continuous controls including acceleration and steering. 
Following SEM2 [47], all experiments are conducted in CARLA under the standard synchronous simulation mode (10 Hz). The Town03 urban map is used throughout the experiments with the Clear Noon weather condition. At the beginning of each episode, the ego vehicle is randomly initialized at different starting locations and is required to reach randomly assigned destinations while avoiding collisions and lane departures. Each episode lasted for a maximum of 1000 environment steps. To evaluate different traffic complexities, two traffic-density settings were considered. The low-density setting contained 1–5 randomly spawned background vehicles, while the high-density setting contained 15–20 ones. The reported results are averaged in both traffic-density settings following SEM2 for a fair comparison.



\begin{table}[t]
    \caption{Hyperparameter settings}
    \label{tab:hyperparameter_setting}
    \centering
    \begin{tabular}{ccc}
        \toprule
        \textbf{Hyperparameter} & \textbf{Description} & \textbf{Value} \\
        \midrule
        $\beta_{IBE}$  &weight for compression and preservation & 0.5 \\
        $\eta,\eta_{\phi_f},\eta_{\phi_b}$ & learning rates & $3\times 10^{-4}$ \\
        $v\_max$ & bound of the value function output & $\pm 100$ \\
        $B$ & number of sampling states in $D_{env}$ & 32 \\
        $k_f$ &step number of forward prediction & 2 \\
        $k_b$ &step number of backward prediction  & 2 \\
        $\tau$ & target EMA rate & 0.01 \\
        $F$ & target update interval & 2 \\
        $\sigma_{\min}$ & minimum policy std & 0.05 \\
        \bottomrule
    \end{tabular}
\end{table}


The main hyper parameters in our experiments are shown in Table \ref{tab:hyperparameter_setting}, and other settings follow the baseline method in TD-MPC \cite{hansen2022temporal}. All experiments were conducted on NVIDIA RTX 4090 GPU and Intel i9-13900KF CPU. Following the methods in \cite{hansen2023td, gao2024enhance}, our experimental results adopt the average value of 3 trials. We report the performance of the baselines using their best results from their original articles for fair comparisons. Since these data are derived from different sources, the tested tasks are also different. The tasks without testing are indicated by "-" in some cases.

\subsection{Baselines and Metrics}
To comprehensively evaluate the performance of IBBL-WM, we conducted comparative experiments with SOTA methods. In DMControl, the robotic simulator, TD-MPC (TM) \cite{hansen2022temporal} and EfficientZero V2 (EZv2) \cite{wang2024efficientzero}, Dreamer V3 (DMv3) \cite{hafner2025mastering}, TD-MPC2 (TMv2) \cite{hansen2023td}, and EADreamer (EAD) \cite{Peng2026From} are selected as comparative methods, where TD-MPC serves as the baseline method in our work, and EfficientZero V2 represents the latest method in MCTS-based RL field. Dreamer V3 is one of the most famous world models, and TD-MPC2 is the most popular latent world model for prediction control. EADreamer is a general event-aware world model framework that jointly predicts future observations and task-relevant events. In CARLA, the autonomous driving simulator, the baseline TD-MPC is also selected as a comparative method. Dreamer V2 (DMv2) \cite{hafner2021mastering} and SEM2 \cite{gao2024enhance} are classic WM-based RL methods and show significant improvement in sample efficiency and overall performance for autonomous driving, so they are also selected as comparative methods.

For fairness, following the methods in \cite{hafner2025mastering}\cite{hansen2022temporal}, we use the episode reward as the evaluation metric in DMControl tasks, with evaluations conducted 20,000 steps. In CARLA, we also use the average reward (AR) as the main metric. In addition, following SEM2, some other driving-relevant metrics that can comprehensively reflect driving performance, including success rate (SR), collision rate (CR), out-of-lane rate (OR), incomplete rate (IR), and average driving distance (ADD) are also selected as the metrics.

\subsection{Experimental Results Compared to SOTA Methods}
The comparative results on the various tasks of DMControl are shown in Table \ref{tab:dmc_results}. Among the 16 testing tasks, the proposed IBBL-WM achieves the highest episode reward on 9 tasks and significantly outperforms all comparative methods in terms of the average episode reward. Specifically, the mean-comEva of IBBL-WM is 14.1\% higher than that of TD-MPC in the DMControl tasks, and IBBL-WM also surpasses TD-MPC2 by 3.7\%, which denotes that IBBL-WM has superior performance compared to previous methods. Additionally, IBBL-WM demonstrates its substantial performance on some challenging tasks such as acrobot-swingup, fish-swim, and finger-turn-hard due to complex and highly nonlinear dynamics as well as redundant observations. The reason is that the proposed BLWM leverages the bidirectional latent world model to reduce model error, leading to more accurate prediction and control, and the IBE is conducive to learning compact and task-relevant latent representations that effectively filter out redundant or task-irrelevant information in latent representations. Unlike achieving the best performance on the tasks with dense rewards such as cartpole-swingup, on tasks with sparse or delayed rewards such as cartpole-swingup-sparse and humanoid-walk, the performance of IBBL-WM is slightly inferior to EfficientZero V2 and TMv2, respectively, since IBBL-WM relies on state-value prediction to retain task-relevant features. However, IBBL-WM still achieves a performance comparable to TD-MPC2 despite relying on value-guided representation learning, suggesting that IBE does not collapse and remains competitive on tasks with sparse rewards.



\begin{table}[t]
\centering
\caption{Comparative results in DMControl. ``-" indicates no testing in the original papers. ``mean-allEva" and ``mean-comEva" indicate average scores over all evaluated tasks and  average scores over the common set of evaluated tasks, respectively.} 
\label{tab:dmc_results}
\resizebox{\linewidth}{!}{
\begin{tabular}{lcccccc}
\toprule
\textbf{Tasks} 
& \textbf{TM} 
& \textbf{TMv2} 
& \textbf{EZv2} 
& \textbf{DMv3}
& \textbf{EAD}
& \textbf{IBBL-WM} \\
\midrule
acrobot-swingup        & 222.8 & 361.1 & 297.7 & 321.9 & 452.1 &\textbf{578.1} \\
cartpole-swingup       & 876.3 & 876.1 & 805.4 & 788.8 & 871.4 &\textbf{877.3} \\
cartpole-swingup-sparse& 558.4 & 844.8 & \textbf{999.2} & 773.4 & 825.8 & 840.0 \\
cheetah-run             & 823.5 & 757.6 & 677.8 & 493.8 & \textbf{874.3} & 767.4 \\
cup-catch               & 983.7 & 984.7 & 969.8 & 957.5 & 966.9 & \textbf{987.2} \\
finger-spin             & 714.1 & 984.6 & 837.1 & 751.5 & 596.7 & \textbf{986.9} \\
finger-turn-hard        & 610.5 & 876.3 & 374.1 & 804.3 & 921.5 & \textbf{975.8} \\
fish-swim               & 681.4 & 610.2 & --    & 601.9 & -- & \textbf{809.0} \\
hopper-hop              & 238.0 & 303.3 & 186.5 & 162.7 & 311.5 &\textbf{398.7} \\
quadruped-run           & 796.1 & \textbf{939.6} & 510.6 & 177.2 & 648.7 & 861.0 \\
quadruped-walk          & 914.7 & \textbf{971.0} & 925.8 & 957.1 & 580.3 & 942.8 \\
reacher-easy            & \textbf{987.0} & 919.4 & 940.3 & 936.9 & 937.7 & 982.4 \\
reacher-hard            & 961.7 & 913.7 & 795.4 & 855.8 & 654.9 & \textbf{975.8} \\
walker-run              & 820.2 & \textbf{820.4} & 657.2 & 514.3 & 784.8 & 807.3 \\
walker-walk             & 978.1 & 978.7 & 944.0 & 878.4 & 942.6 &\textbf{980.7} \\
humanoid-walk           & 831.7 & \textbf{884.8} & -- & 755.6 & -- & 857.8 \\
\midrule
\textbf{mean-allEva}
& 749.9 & 814.1 & 708.6 & 670.7 & 740.7 & \textbf{851.8} \\
\midrule
\textbf{mean-comEva}
& 748.9 & 823.7 & 708.6 & 669.5 & 740.7 & \textbf{854.4} \\
\bottomrule
\end{tabular}
}
\end{table}

\begin{table}[t]
\centering
\caption{Comparative results in CARLA. }
\setlength{\tabcolsep}{2pt} 
\label{tab:carla_results}
\resizebox{\columnwidth}{!}{
\begin{tabular}{lcccc}
\toprule
\textbf{Metric} & \textbf{DMv2} & \textbf{SEM2} & \textbf{TM} & \textbf{IBBL-WM} \\
\midrule
SR (\%) $\uparrow$ & 71.0 $\pm$ 5.7 & 96.7 $\pm$ 1.7 & 94.3 $\pm$ 2.3 & \textbf{97.9 $\pm$ 1.9} \\
CR (\%) $\downarrow$ & 29.2 $\pm$ 5.7 & 3.3 $\pm$ 1.7 & \textbf{0.0} $\pm$ \textbf{0.0} & \textbf{0.0} $\pm$ \textbf{0.0} \\
OR (\%) $\downarrow$ & \textbf{0.0 $\pm$ 0.0} & \textbf{0.0 $\pm$ 0.0} & \textbf{0.0 $\pm$ 0.0} & \textbf{0.0 $\pm$ 0.0} \\
IR (\%) $\downarrow$ & \textbf{0.0 $\pm$ 0.0} & \textbf{0.0 $\pm$ 0.0} & 1.9 $\pm$ 1.7 & 1.1 $\pm$ 1.9 \\
ADD (m) $\uparrow$ & 55.5 $\pm$ 2.7 & 70.8 $\pm$ 0.3 & 110.2 $\pm$ 12.6 & \textbf{143.2 $\pm$ 19.9} \\
AR $\uparrow$ & 1655.9 $\pm$ 314.8 & 2719.1 $\pm$ 158.4 & 2680.2 $\pm$ 24.8 & \textbf{3134.8 $\pm$ 398.8} \\
\bottomrule
\end{tabular}
}
\end{table}

Table \ref{tab:carla_results} shows the comparative results in CARLA. The experimental results indicate that IBBL-WM outperforms the comparative methods in terms of most of the metrics of evaluating autonomous driving performance. In particular, IBBL-WM achieves an average reward of 3,134.8, denoting distinct improvements of approximately 15.3\% and 89\% over SEM2 and Dreamer V2, respectively. The performance in the average driving distance of IBBL-WM is particularly notable thanks to the proposed BLWM that decreases the model error in long-horizon predictions, enabling the vehicle agent to generate safe trajectories. IBBL-WM exhibits an incomplete rate of 1.1\%, but the rates of collision and out-of-lane are 0, which is because IBBL-WM tends to wait or stop to avoid risks rather than adopt aggressive polices such as SEM2 when faced with extreme dangers or highly uncertain situations. It is observed that the collision rates of all the methods except DMv2 and the out-of-lane rates of all methods are relatively low, because unlike open-world autonomous driving benchmarks involving highly interactive traffic or adverse weather conditions, the current benchmark mainly evaluates continuous decision-making and trajectory planning in a fixed urban environment. Mature model-based RL methods can achieve low collision rates and out-of-lane rates after sufficient training. 

\subsection{Ablation Studies}
To evaluate the effectiveness the proposed IBE and BLWM, respectively, TD-MPC is adopted as the baseline for ablation studies, and we compare IBBL-WM with the following three methods: 1) the baseline method TD-MPC, 2) IBBL-WM without the bidirectional latent world model (IBBL-WM w/o BLWM), and 3) IBBL-WM without the information bottleneck encoder (IBBL-WM w/o IBE). The tasks of Quadruped-Run, Hopper-hop, Acrobot-swingup and Finger-trun-hard in DMControl, four representative tasks for evaluating MBRL methods in previous work \cite{hafner2025mastering, hansen2023td}, are used as the evaluation environment since these tasks involves complex continuous control with rich contact dynamics and fast-paced locomotion, which poses significant challenges for accurate dynamics modeling and long-horizon planning.

\begin{figure}[tb!]
\centering
\subfloat[Quadruped-run]{
\includegraphics[width=0.47\columnwidth]{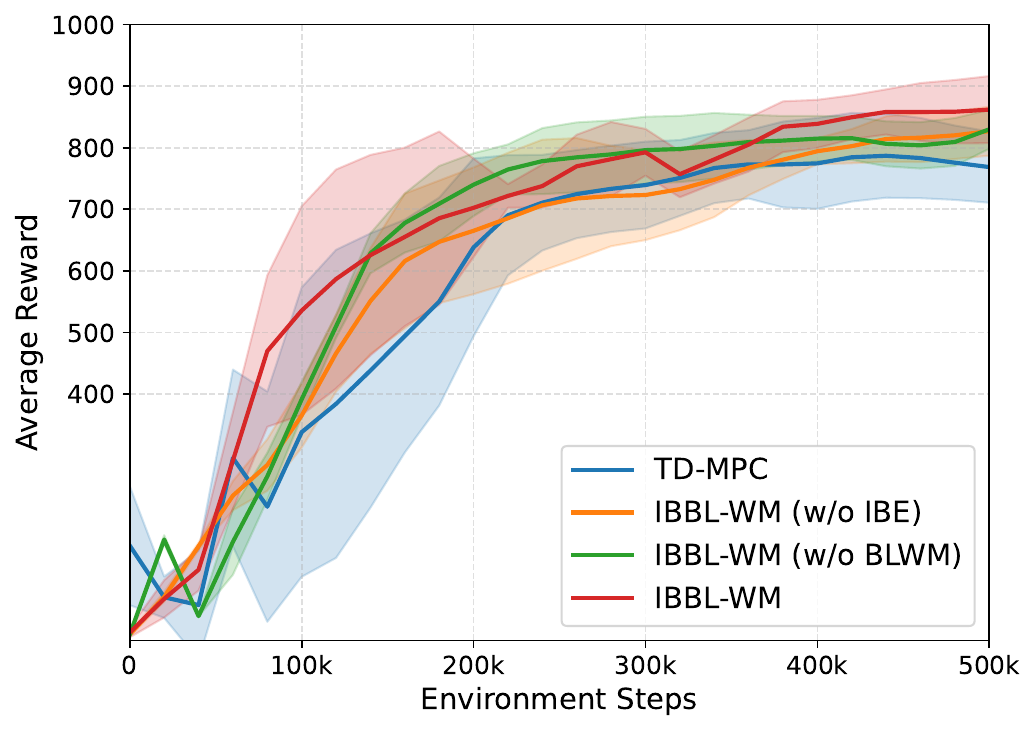}
}
\hfill
\subfloat[Hopper-hop]{
\includegraphics[width=0.47\columnwidth]{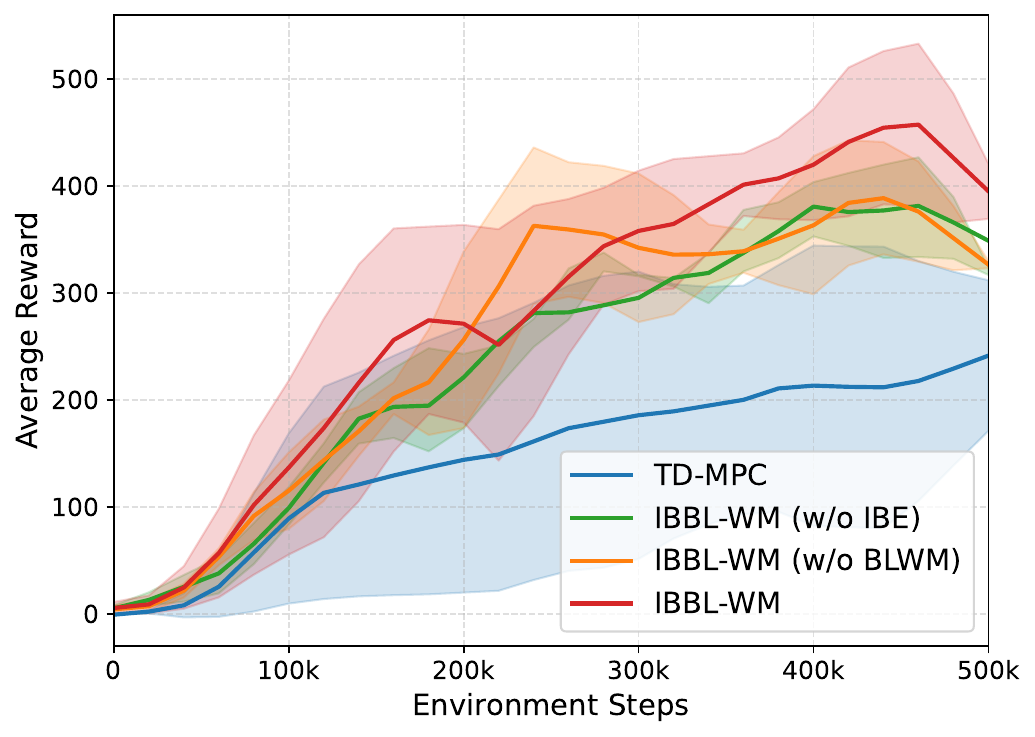}
}
\hfill
\subfloat[Acrobot-swingup]{
\includegraphics[width=0.47\columnwidth]{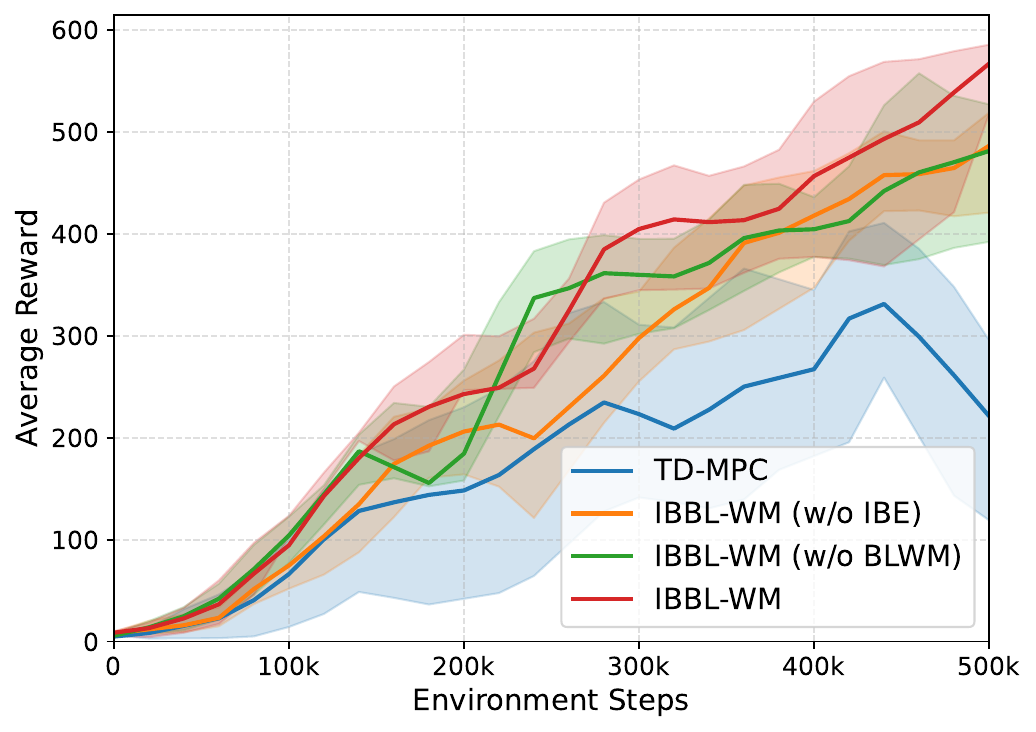}
}
\hfill
\subfloat[Finger-turn-hard]{
\includegraphics[width=0.47\columnwidth]{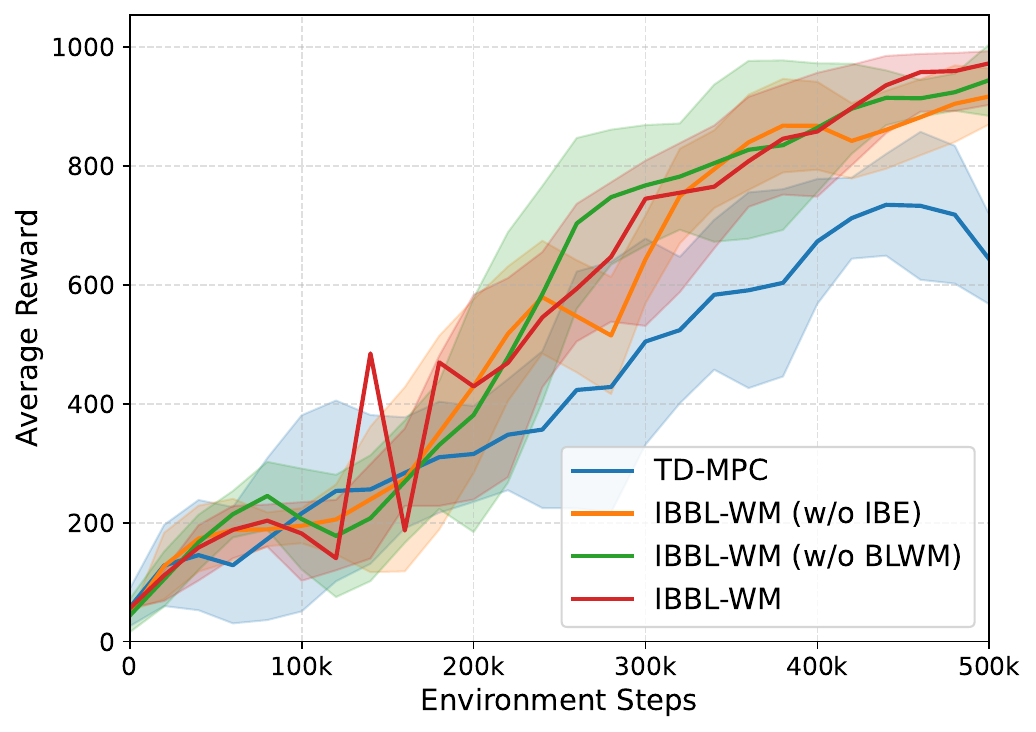}
}
\caption{Ablation study results in DMControl.}
\label{fig:ablation}
\end{figure}

Fig. \ref{fig:ablation} shows the average rewards for all comparative methods in the ablation studies, which exhibit different learning performance, enabling a more comprehensive evaluation of the contributions of IBE and BLWM. Across the four tasks, the IBBL-WM without BLWM method, which only incorporates IBE, achieves performance improvements of around 10\%, 40\%, 15\% and 25\% compared to TD-MPC across the tasks of Quadruped-Run, Hopper-hop, Acrobot-swingup and Finger-trun-hard, respectively, and exhibits faster increase during the early training stage, which indicates that IBE can effectively filter out redundant information and make the encoded latent features more suitable for model-based policy generation. Similarly, the IBBL-WM without IBE method that only integrates BLWM can also achieve improvements and superior performance comparable to the IBBL-WM without BLWM method  across the four tasks in the middle and later training stages, indicating that BLWM can simultaneously leverage past and future information for more accurate state prediction. IBBL-WM achieves the best performance, indicating a significant improvement in learning efficiency and control performance.


\subsection{Model Error Analysis of WMs}
Following the model error evaluation method in MBPO \cite{janner2019trust}, we quantitatively analyze the effectiveness of BLWM in reducing the prediction error by comparing the cumulative model errors of forward prediction and bidirectional prediction during multi-step prediction processes. We sample trajectories with $k_f+k_b$ steps from the real environment as ground trues. The forward model performs rollout prediction starting from the current time step to the future $k_f+k_b$ time steps, while the bidirectional model simultaneously performs rollout prediction from the current time step to the past $k_b$ steps and future $k_f$ time steps, respectively. The cumulative model error is defined as the MSE between the predicted latent features and their corresponding latent representations of the ground trues.

\begin{figure}[tb!]
  \centering
  \includegraphics[width=0.48\textwidth]{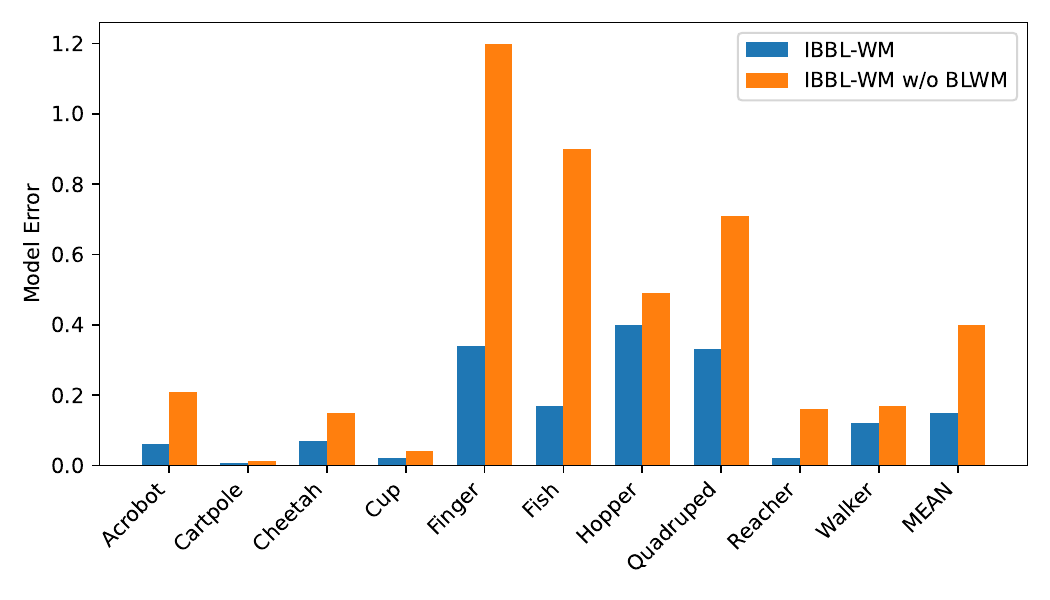}
  \caption{Model errors across different tasks. }
  \label{fig:me}
\end{figure}

As shown in Fig. \ref{fig:me}, the model errors of IBBL-WM in all the tasks are lower than those of the forward-only prediction WM (IBBL-WM w/o BLWM), and the model error of the forward prediction model is 2.6 times higher than that of IBBL-WM. The advantage of bidirectional prediction is particularly pronounced in environments involving complex contact dynamics, such as Finger, Fish and Quadruped, where the forward prediction WM suffers from significant error accumulation due to the long-horizon prediction, with the model error around 1.2 in the Finger task. In contrast, IBBL-WM effectively suppresses these errors to approximately 0.34. Conversely, in periodic locomotion tasks such as Walker and Hopper, the performance gap narrows as the dynamics are inherently stable and predictable. 

\subsection{Noise Robustness Analysis}
To verify the noise robustness of the proposed information bottleneck encoder to extract task-relevant information while filtering out noise, we conducted two additional anti-noise experiments based on Gaussian noise and salt-pepper noise. IBBL-WM without IBE is used as the comparative method.

We first simulate continuous sensor noise by adding zero-mean Gaussian noise with various standard deviations $\sigma_g$ to the input data in the evaluation process. We set $\sigma_g$ to different values, including 0.0, 0.1, 0.2 and 0.3 in CARLA. As shown in Tables \ref{tab:noise_comparison_transposed}, when $\sigma_g$ is set to 0.1, IBBL-WM still maintains a high success rate of 95.2\%, representing only a 2.7\% decrease compared to the noise-free baseline, and its average reward remains at a high value of 2339.9. In contrast, IBBL-WM without IBE shows an obvious decrease in both the success rate and the average reward to 86.3\% and 1449.4, respectively, indicating that IBBL-WM can effectively counteract mild or moderate noises. When $\sigma_g$ further increases, the success rate of IBBL-WM decreases to 58.0\%, which denotes that the method does not completely fail and still retains a certain degree of obstacle avoidance and navigation capability. The average reward of IBBL-WM without IBE sharply drops to 127.3, and the success rate reduces to 22.6\%, indicating that the vehicle agent is largely unable to complete driving tasks. Under the perturbation of high level noise like $\sigma_g=0.3$, the task-relevant information is overwhelmed by noise, where the proposed IBE struggles to recover sufficient information from highly corrupted observations, leading to a low average reward and a low success rate.

To simulate heavy-rain conditions in driving scenarios, we also add salt-pepper noise with different intensities $p_{sp}$ to the input data following the settings in \cite{gao2024enhance}. As shown in Tables \ref{tab:noise_robustness}, IBBL-WM outperforms IBBL-WM w/o IBE under different $p_{sp}$. When $p_{sp}=0.05$, the average reward and the success rate of IBBL-WM without IBE and IBBL-WM slightly decease, indicating that low sensor noise has little impact on the methods with and without IBE. When $p_{sp}$ increases to 0.15, the average reward and the success rate of IBBL-WM without IBE reduce to 1361.7 and 67.3\%, respectively, but IBBL-WM can remain at 2247.7 and 84.7\%, respectively., which denotes that IBE is beneficial for noise resistance.

\begin{table}[tb!]
    \caption{Experimental Results Under Different Gaussian Noise Levels.}
    \label{tab:noise_comparison_transposed}
    \centering
    \resizebox{\columnwidth}{!}{%
        \begin{tabular}{c|cc|cc}
            \toprule
            \multirow{2}{*}{\textbf{$\sigma_g$}} & 
            \multicolumn{2}{c|}{\textbf{Average Reward} $\uparrow$} & 
            \multicolumn{2}{c}{\textbf{Success Rate \%} $\uparrow$} \\
             & w/o IBE & IBBL-WM & w/o IBE & IBBL-WM \\
            \midrule
            0.0 & 2680.2 $\pm$ 24.8 & 3134.8 $\pm$ 398.8 & 94.3 $\pm$ 2.3 & 97.9 $\pm$ 1.9 \\
            0.1 & 1449.4 $\pm$ 178.4 & 2339.9 $\pm$ 318.5 & 86.3 $\pm$ 2.2 & 95.2 $\pm$ 2.8 \\
            0.2 & 127.3 $\pm$ 527.3 & 379.9 $\pm$ 438.7  & 22.6 $\pm$ 17.6 & 58.0 $\pm$ 14.3  \\
            0.3 & -6491.6 $\pm$1912.6 & -669.2 $\pm$ 1267.4 & 0.3  $\pm$ 0.2 & 17.3 $\pm$ 8.1 \\
            \bottomrule
        \end{tabular}%
    }
\end{table}

\begin{table}[tb!]
    \caption{Experimental Results Under Different Salt-pepper Noise Levels.}
    \label{tab:noise_robustness}
    \centering
    \resizebox{\columnwidth}{!}{%
        \begin{tabular}{c|cc|cc}
            \toprule
            \multirow{2}{*}{\textbf{$p_{sp}$}} & 
            \multicolumn{2}{c|}{\textbf{Average Reward} $\uparrow$} & 
            \multicolumn{2}{c}{\textbf{Success Rate \%} $\uparrow$} \\
             & w/o IBE & IBBL-WM & w/o IBE & IBBL-WM \\
            \midrule
            0.00    & 2680.2 $\pm$ 24.8 & 3134.8 $\pm$ 398.8 & 94.3 $\pm$ 2.3 & 97.9 $\pm$ 1.9 \\
            0.05 & 2492.6 $\pm$ 52.7 & 3078.4 $\pm$ 287.5  & 93.1 $\pm$ 2.6 & 97.2 $\pm$ 1.7 \\
            0.10 & 2036.7 $\pm$ 173.8 & 2779.1 $\pm$ 264.9 & 83.5 $\pm$ 12.4 & 92.3  $\pm$ 8.6\\
            0.15 & 1361.7 $\pm$ 443.2 & 2247.7 $\pm$ 412.6 & 67.3 $\pm$ 16.8 & 84.7 $\pm$13.5\\
            \bottomrule
        \end{tabular}%
    }
\end{table}

\subsection{Computational Analysis}
The model computational load that affects the training time and real-time performance is a significant metric for decision systems. To evaluate the model computational load of IBBL-WM, we conduct an additional experiment, where the inference time (IT), the training time (TT), the occupied GPU memory (GM) and the parameter number (PN) of the three methods, including the baseline TD-MPC (IBBL-WM w/o IBE and BLWM), the forward model (IBBL-WM w/o BLWM), and the bidirectional model (IBBL-WM) are listed in Table \ref{tab:modelCom}. The average time of one-step inference for about 20,000 steps is calculated as the inference time, and the training time is reported using the means of all tasks. 

The training time, occupied GPU memory, and  parameter number of IBBL-WM are indeed significantly larger than those of the forward model since the backward model is used in the training stage, but these metrics do not affect the real-time performance of decision systems. The inference time of the bidirectional model is 4.8 ms and is a little more than that of 4.61 ms for TD-MPC, because the backward model in IBBL-WM is only used in the training stage and not in the inference stage. The slight increase in time is caused by IBE rather than BLWM. Nevertheless, it still meets the requirements of most practical decision systems.

\begin{table}[t]
\centering
\caption{Comparative Results of Model Complexity. }
\setlength{\tabcolsep}{2pt} 
\label{tab:modelCom}
\resizebox{\columnwidth}{!}{
\begin{tabular}{lcccc}
\toprule
\textbf{Method} & \textbf{IT(ms)} & \textbf{TT(h)} & \textbf{GM(GB)} & \textbf{PN(M)} \\
\midrule
TD-MPC       &4.61    &3.6  &2.39   &1.54 \\
forward model  &4.67    &3.9  &3.05   &1.84 \\
bidirectional model  & 4.80    &5.2  &5.92   &3.17 \\
\bottomrule
\end{tabular}
}
\end{table}

\subsection{Sensitivity Analysis of Rollout Depth}
To evaluate the sensitivity of the rollout depth, we set $k_f=k_b=k$ and evaluate $k\in\{1,2,3\}$ across 15 representative tasks in DMControl. All other configurations remain unchanged. Each setting is trained with three random seeds, and each trained model is evaluated over 10 episodes. As shown in Table \ref{tab:k_sensitivity}, a few challenging tasks are kinds of sensitive to the rollout depth. For example, on hopper-hop, the reward decreases from 398.7 at $k=2$ to 250.2 and 246.0 when $k=1$ and $k=3$, respectively. Similarly, quadruped-run shows a noticeable performance drop when $k$ deviates from 2. These results suggest a trade-off between temporal information and prediction error. A shorter rollout provides insufficient temporal context, whereas a longer rollout accumulates larger prediction errors, consistent with the analysis in Section IV-B. The intermediate setting $k=2$ achieves the highest average reward while limiting the worst-case performance degradation. The average rewards are 807.5, 859.6, and 806.6 for $k=1,2,3$, respectively, with a maximum difference of 6.6\% relative to the best setting $k=2$, showing that the overall performance remains relatively stable.

\begin{table}[t]
\centering
\caption{Results of Different Rollout Depth.}
\label{tab:k_sensitivity}
\resizebox{\columnwidth}{!}{
\begin{tabular}{lccc}
\toprule
\textbf{Tasks} & $\boldsymbol{k=1}$ & $\boldsymbol{k=2}$  & $\boldsymbol{k=3}$ \\
\midrule
acrobot-swingup         & 311.2 & \textbf{578.1} & 460.0 \\
cartpole-swingup        & \textbf{881.8} & 877.3 & 881.2 \\
cartpole-swingup-sparse & 837.3 & 840.0 & \textbf{844.0} \\
cheetah-run             & 752.0 & 767.4 & \textbf{795.4} \\
cup-catch               & 987.3 & 987.2 & \textbf{988.1} \\
finger-spin             & 985.6 & \textbf{986.9} & 984.1 \\
finger-turn-hard        & 959.3 & \textbf{975.8} & 832.3 \\
fish-swim               & \textbf{830.1} & 809.0 & 804.4 \\
hopper-hop              & 250.2 & \textbf{398.7} & 246.0 \\
quadruped-run           & 637.6 & \textbf{861.0} & 597.9 \\
quadruped-walk          & \textbf{961.5} & 942.8 & 938.2 \\
reacher-easy            & \textbf{988.5} & 982.4 & 988.2 \\
reacher-hard            & 974.5 & 975.8 & \textbf{978.0} \\
walker-run              & 775.4 & \textbf{807.3} & 780.9 \\
walker-walk             & 979.7 & \textbf{980.7} & 980.1 \\
\midrule
\textbf{Mean}           & 807.5 & \textbf{859.6} & 806.6 \\
\bottomrule
\end{tabular}}
\end{table}


\section{Conclusions}
In this work, we proposed an information bottleneck encoded bidirectional latent world model for predictive control. By integrating decision-oriented representation compression with bidirectional latent dynamics regularization, the proposed method effectively reduces model error accumulation and improves the ability to resist input noise in complex control tasks. Extensive evaluations on robotic control and autonomous driving benchmarks demonstrate consistent performance gains over state-of-the-art MBRL methods. A limitation of IBBL-WM is that IBE relies on informative value supervision for task-relevant feature retention. In sparse-reward scenarios, weak value signals may reduce the effectiveness of feature retention and lead to excessive information compression, resulting in degraded performance. Future work will explore adaptive IB weighting strategies that dynamically balance compression and feature retention according to the informativeness of the task signal, particularly for sparse-reward environments. In addition, extending the method to more diverse real-world scenarios is also our future work.


\appendix


\subsection{Proof for Lemma 1}

Let the $k$-step backward model error be defined as:
\begin{equation}
e_k^b = d_{\mathrm{TV}}\big(\hat{p}^b_{t-k} \,\|\, p^b_{t-k}\big).
\end{equation}

For simplicity, we consider the discrete latent state space. The backward model induces the probability factorization:
\begin{equation}
\hat{p}^b_{t-1}(z)
=
\sum_{z',a}
\hat{p}^b_{t-1}(z \mid z', a)\,
\hat{p}^b_t(z', a).
\end{equation}

Moreover, we have:
\begin{equation}
\hat{p}^b_t(z', a)
=
\hat{p}^b_t(z') \, \hat{\pi}_{\phi_b}^b(a \mid z').
\end{equation}

According to Theorem B.1 in MBPO \cite{janner2019trust}, we obtain:
\begin{align}
\left| \hat{p}^b_{t-1}(z) - p^b_{t-1}(z) \right|
&\le \sum_{z',a} \hat{p}^b_t(z',a)\left| p^b(\cdot) - \hat{p}^b(\cdot)\right| \nonumber \\
&\quad + \sum_{z',a} p^b(z \mid z',a)\left| \hat{p}^b_t(z',a) - p^b_t(z',a)\right|
\end{align}

The backward model error at time step $t$ can be decomposed into:
(i) one-step model error,
(ii) one-step policy error,
and (iii) the propagated error from the previous time step.

We first express the backward model error at time step $t$ as:
\begin{equation}
\begin{aligned}
e_{t-1}^b
&= d_{\mathrm{TV}}(\hat{p}_{t-1}^b(z)\,\|\,p_{t-1}^b(z)) \\
&= \frac{1}{2}\sum_s \left|\hat{p}_{t-1}^b(z) - p_{t-1}^b(z)\right| \\
&\le \frac{1}{2}\sum_{z'} \Big(
\mathbb{E}_{a,z'}\big[
\left|\hat{p}^b(z\mid z',a) - p^b(z\mid z',a)\right|
\big] \\
&\quad + \sum_{z',a} p^b(z\mid z',a)
\left|\hat{p}^b_t(z',a) - p^b_t(z',a)\right|
\Big) \\
&= \mathbb{E}_{z',a}\Big[
d_{\mathrm{TV}}\big(\hat{p}^b(z\mid z',a)\,\|\,p^b(z\mid z',a)\big)
\Big] \\
&\quad + \frac{1}{2}\sum_{z'} \Big(
\left|\hat{p}^b_t(z',a)\hat{\pi}^b(a\mid z')
- p^b_t(z',a)\pi^b(a\mid z')\right|
\Big) \\
&\le \varepsilon_m^b
+ d_{\mathrm{TV}}(\hat{p}^b_t(z')\,\|\,p^b_t(z')) \\
&\quad + \mathbb{E}_{z'}\Big[
d_{\mathrm{TV}}(\hat{\pi}^b(\cdot\mid z')\,\|\,\pi^b(\cdot\mid z'))
\Big] \\
&\le \varepsilon_m^b
+ d_{\mathrm{TV}}(\hat{p}^b_t(z')\,\|\,p^b_t(z'))
+ \varepsilon_\pi^b \\
&= \varepsilon_m^b + \varepsilon_\pi^b + e_t^b.
\end{aligned}
\end{equation}

By applying the probabilistic factorization of the backward transition and standard decomposition of TVD, we can obtain:
\begin{equation}
e_{t-1}^b
\le
\varepsilon_m^b + \varepsilon_\pi^b + e_t^b,
\end{equation}
where $\varepsilon_m^b$ denotes the one-step model error and $\varepsilon_\pi^b$ denotes the one-step policy error.

Let $\varepsilon^b = \varepsilon_m^b + \varepsilon_\pi^b$,
we can obtain the recursive inequality:
\begin{equation}
e_{t-1}^b \le \varepsilon^b + e_t^b.
\end{equation}

Unrolling the recursion:
\begin{equation}
e_{t-k}^b \le \varepsilon^b + e_{t-k+1}^b \le \cdots \le k \varepsilon^b+e_t^b.
\end{equation}

Since the rollout is initialized from the anchor state $z_t$ encoded by $q_\phi(z_t|s_t)$, we assume that the latent state used for rollout is obtained from the stochastic encoder $q_\phi(z_t|s_t)$ rather than the ideal latent state distribution $p(z_t|s_t)$, and we also assume that the encoder approximation error is bounded by Eq. \ref{assumption2}.
\begin{equation}
d_{\mathrm{TV}}
\left(
q_\phi(z_t|s_t)
\|
p(z_t|s_t)
\right)
\leq
\varepsilon_{\mathrm{enc}},
\label{assumption2}
\end{equation}
where $p(z_t|s_t)$ denotes the ideal latent distribution. Therefore, $e_{t-k}^b \le k \varepsilon^b + \varepsilon_{\mathrm{enc}}$. Similarly, the forward model satisfies:
\begin{equation}
e_k^f \le  k \varepsilon^f+\varepsilon_{\mathrm{enc}}.
\end{equation}

\subsection{Proof for Theorem 1}

We first recall the error bounds of the forward and backward models, respectively, as $
(k_f + k_b)\varepsilon^f+\varepsilon_{\mathrm{enc}}$ and
$\max\left(k_f \varepsilon^f,\; k_b \varepsilon^b\right)
+\varepsilon_{\mathrm{enc}}
\le \varepsilon^f \max\left(k_f,\; Ck_b\right)
+\varepsilon_{\mathrm{enc}}.$

We now analyze the cases where the bidirectional model achieves a smaller error than the unidirectional forward model. Specifically, it requires:
\begin{equation}
\max\left(k_f, Ck_b\right) < k_f + k_b.
\end{equation}



Since $k_f, k_f$, and $k_b$ are positive, $k_f < k_f + k_b$ always holds. We only need to consider the case $Ck_b < k_f + k_b$, which requires:
\begin{equation}
C < 1 + \frac{k_f}{k_b}.
\label{equ:C_condition}
\end{equation}
The condition in Eq.\ref{equ:C_condition} can be satisfied by either reducing the backward rollout length \(k_b\) or increasing the forward rollout length \(k_f\), making the bidirectional formulation strictly more effective than the unidirectional forward model. Therefore, the bidirectional model can achieve a tighter error bound than the unidirectional forward model when this constant is satisfied. 

\subsection{Empirical Verification of Forward and Backward Prediction Errors}

To verify the theorem derived in APPENDIX B, we measure the one-step forward prediction error $\varepsilon^f$ and the backward prediction error $\varepsilon^b$ on DMControl tasks, where $\varepsilon^f$ and $\varepsilon^b$ are measured as the mean squared error (MSE) between the predicted latent states and the encoded ground-truth latent states, i.e., $\varepsilon^f = \mathbb{E}\|\hat{z}_{t+1}-z_{t+1}\|^2$ and $\varepsilon^b = \mathbb{E}\|\hat{z}_{t-1}-z_{t-1}\|^2$. In addition, the reported error contains only the one-step latent prediction error of the world model, and does not include the policy error or the reward prediction error. Table \ref{tab:forward_backward_error} shows the forward  and backward errors, as well as the ratio $C$.


As predicted by the analysis, the backward prediction error is slightly larger than the forward prediction error in all tasks. More importantly, the ratio $C$ is consistently lower than the theoretical limit of $2$. The experimental results show that backward prediction errors are moderately higher than forward prediction errors, with task-wise MSE ratios ranging from 1.01 to 1.96 (with the mean 1.35). Although MSE differs from the TVD-based errors used in Theorem 1, these results provide empirical evidence that backward prediction remains comparably learnable across the evaluated tasks.

\begin{table}[t]
\centering
\caption{One-step Forward and Backward Prediction Errors across different tasks in DMControl}
\label{tab:forward_backward_error}
\begin{tabular}{lccc}
\hline
Task & $\varepsilon^f$ (Forward Error) & $\varepsilon^b$ (Backward Error) & $C = \varepsilon^b/\varepsilon^f$ \\
\hline
Acrobot   & 0.1204 & 0.1211 & 1.0058 \\
Cartpole  & 0.0071 & 0.0096 & 1.3521 \\
Cheetah   & 0.1140 & 0.1439 & 1.2623 \\
Cup       & 0.0965 & 0.1513 & 1.5679 \\
Finger    & 0.2582 & 0.2964 & 1.1479 \\
Fish      & 0.0307 & 0.0386 & 1.2573 \\
Hopper    & 0.3114 & 0.5737 & 1.8423 \\
Quadruped & 2.1093 & 2.7681 & 1.3123 \\
Reacher   & 0.0162 & 0.0318 & 1.9630 \\
Walker    & 0.1931 & 0.2648 & 1.3713 \\
\hline
Mean      & 0.32569 & 0.43993 & 1.3508 \\
\hline
\end{tabular}
\end{table}

\subsection{Rollout-Error versus Horizon Analysis }
\begin{figure}[tb!]
\centering
\includegraphics[width=0.48\textwidth]{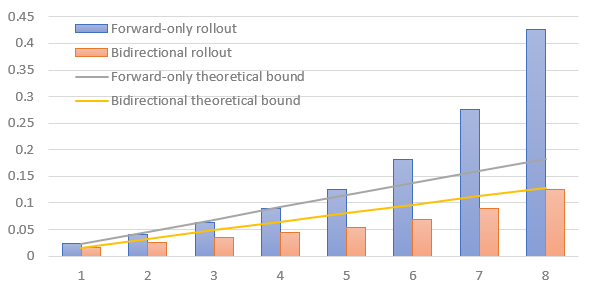}
\caption{Rollout error for forward-only and bidirectional forward-branch models.}
\label{fig:rollout_horizon}
\end{figure}

This subsection empirically verifies the error accumulation stated in Lemma~1 with multi-step rollout on a trained Cartpole-swingup-sparse model. Starting from the same true latent state $z_t$, the pure forward model rolls out iteratively, while the bidirectional model $(k_f=k_b=2)$ runs its forward and backward branches separately. We only evaluate the forward branch of the bidirectional model for consistent comparison. Fig.~\ref{fig:rollout_horizon} shows MSE accumulated latent prediction error over rollout depth, together with theoretical curves from linear one-step-error accumulation for unidirectional and bidirectional models. As rollout depth increases from 1 to 8, the prediction error of the pure forward model rises and accelerates at longer horizons, deviating from theoretical linear growth. In contrast, the forward-branch error of the bidirectional model is consistently lower.

\bibliographystyle{IEEEtran}
\bibliography{ref}

\vfill
 
\vspace{11pt}

\end{document}